\def\IncludeSupplement{1}
\documentclass[10pt,twocolumn,letterpaper]{article}

\usepackage[pagenumbers]{cvpr}

\usepackage[T1]{fontenc}
\usepackage{amsmath,amssymb,amsthm,mathtools}
\usepackage{graphicx,booktabs,array,multirow}
\usepackage{microtype}
\usepackage{dblfloatfix}
\usepackage{nicefrac}
\usepackage{multirow}
\usepackage{tikz}
\usetikzlibrary{arrows.meta,positioning,calc}
\definecolor{cvprblue}{rgb}{0.21,0.49,0.74}
\definecolor{draftorange}{rgb}{0.63,0.28,0.05}
\usepackage[pagebackref,breaklinks,colorlinks,allcolors=cvprblue]{hyperref}
\newtheorem{theorem}{Theorem}
\newtheoremstyle{compact}{4pt}{4pt}{\itshape}{}{\bfseries}{.}{.5em}{}
\theoremstyle{compact}
\newtheorem{proposition}[theorem]{Proposition}
\theoremstyle{plain}

\newcommand{\R}{\mathbb{R}}

\newcommand{\T}{\mathbb{T}}
\newcommand{\ind}{\mathbf{1}}
\newcommand{\ii}{\mathrm{i}}
\newcommand{\conj}[1]{\overline{#1}}

\newcommand{\logit}{\operatorname{logit}}
\newcommand{\softmax}{\operatorname{softmax}}
\newcommand{\Repart}{\operatorname{Re}}
\newcommand{\Impart}{\operatorname{Im}}
\newcommand{\GaugeModel}{\textsc{Gauge}}
\newcommand{\TypedModel}{\textsc{Typed-Packed}}
\newcommand{\UCRModel}{\textsc{UCR}}
\newcommand{\PaperTitle}{Continuous Color Equivariance in Log-Odds Space for Robust Image Recognition}

\makeatletter
\renewcommand{\paragraph}{%
  \@startsection{paragraph}{4}{\z@}%
    {.35em}
    {-1em}
    {\normalfont\normalsize\bfseries}%
}
\makeatother

\newcommand{\FSU}{\operatorname{FSU}}

\newtheorem{fsutheorem}[theorem]{Theorem}

\theoremstyle{definition}

\theoremstyle{remark}

\theoremstyle{plain}

\title{\PaperTitle}

\def\confName{CVPR}
\def\confYear{2027}
\newif\ifdraftnotes
\draftnotestrue
\newif\ifincludesupplement
\ifdefined\IncludeSupplement
  \includesupplementtrue
\else
  \includesupplementfalse
\fi

\author{
    Zhikun Xu$^{1,2,*}$ \quad
    Yulong Yang$^{1}$ \quad
    Christine Allen-Blanchette$^{1}$\\[4pt]
    $^{1}$Princeton University \quad
    $^{2}$Tsinghua University\\[3pt]
    {\small $^{*}$Corresponding author:
    \texttt{zk-xu23@mails.tsinghua.edu.cn}}
}

\allowdisplaybreaks
\makeatletter
\let\SupplementaryPaperTitle\@title
\renewcommand{\maketitlesupplementary}{%
    \begin{center}
        {\Large\bfseries \SupplementaryPaperTitle\par}
        \vspace{0.5em}
        {\large Supplementary Material\par}
    \end{center}
    \vspace{1em}
}
\makeatother
\makeatletter
\renewcommand{\paragraph}{%
    \@startsection{paragraph}{4}{\z@}%
    {-0.5ex \@plus -0.2ex \@minus -0.1ex}%
    {-1em}%
    {\normalfont\normalsize\bfseries}%
}
\makeatother
\begin{document}
\maketitle
\begin{abstract}
    Color carries discriminative information for visual recognition, yet changes in illumination, camera response, and image processing alter the observed color and can degrade classification accuracy. Color-equivariant networks address this problem by making features transform predictably with color while retaining color information. Existing designs, however, are exactly equivariant only to a discrete set of sampled transformations, whereas real color changes are continuous. We introduce continuous color-equivariant networks (Con-CEN), which are provably equivariant to continuous hue, saturation, and value (HSV) transformations without a sampled color-group dimension and apply to both Transformers and CNNs. We model hue changes as rotations and saturation and value changes as log-odds translations that remain within their bounded intervals, and represent both with rotation and shear matrices. An invariant context stream computes attention weights or convolutional gates, while an equivariant stream propagates absolute color information through the network to the classifier, which can then exploit color when it is informative. Experiments show that the features follow the predicted transformations exactly, and Con-CEN reduces classification error under random HSV shifts on five natural-image benchmarks and under five common photographic adjustments.
\end{abstract}

\section{Introduction}
Color complements shape in visual recognition, and learned features can respond jointly to object identity and color~\cite{engilberge2017color}. Yet the appearance of an object also depends on illumination, camera response, and image processing~\citep{afifi2019else,hendrycks2019benchmarking,de2021impact}. A network should therefore learn useful color distinctions while remaining robust to changes in acquisition conditions. Accounting for this variation requires a representation that separates changes in appearance from the color information relevant to classification.

Data augmentation techniques address this problem by exposing a network to a wider range of appearances~\cite{hendrycks2020augmix,hendrycks2021manyfaces,zini2023planckian}. It improves robustness without requiring a new architecture, but it raises training cost, constrains the features only on the perturbations it samples, and can suppress discriminative cues when the color perturbations are strong~\cite{zini2023planckian}. Color-invariant representations instead guarantee robustness to the modeled variation by removing it through their construction~\citep{geusebroek2001color,lengyel2021zero}, but any class information carried by that variation becomes unavailable to the classifier. Color-equivariant networks avoid this trade-off by mapping each color change to a known transformation of the features, which allows filters to share information across appearances while retaining their color differences~\citep{lengyel2023color,yang2025learning,yang2026hypertoroidal}. Like group convolutions on other continuous groups~\citep{bekkers2019b,finzi2020generalizing,cohen2016group,kondor2018generalization}, these networks represent the color group by a finite set of sampled transformations, so their equivariance is exact only at the samples, whereas real color changes are continuous. Bounded saturation and luminance pose a further difficulty, since ordinary translations can leave their valid intervals. Translating them with clipping introduces boundary artifacts, and mathematical workarounds~\citep{yang2026hypertoroidal} restore an exact cyclic action, but the lifted group must still be sampled discretely.

Both limitations can be avoided by transforming saturation and value through their log-odds rather than translating them directly. In hue, saturation, and value (HSV) coordinates, a log-odds shift keeps each value within its interval and composes additively, so together with hue rotations it defines a continuous group action directly on the bounded intervals, without clipping or a covering space~\citep{maron2017convolutional,haim2019surface,yang2026hypertoroidal}. This action has an exact linear representation, a rotation for hue and a shear for saturation and value, and equivariance can therefore be imposed by constraining linear maps to commute with these matrices~\citep{weiler2019steerable,finzi2020generalizing} rather than by sampling the group. Because the shear preserves neither norms nor inner products, standard attention, normalization, and nonlinearities cannot act on color features directly. Invariant scalars can nevertheless combine equivariant features without altering their transformation law~\citep{villar2021scalars}, so attention weights and gates can be computed from an invariant description of the image and applied linearly to the color features.

We build on these properties to propose Con-CEN, a continuous color-equivariant architecture for Transformers and CNNs. An invariant context stream encodes color relative to the rest of the image, which a global HSV transformation leaves unchanged, and passes it through an ordinary Transformer or ResNet, from which the attention weights and gates are computed. An equivariant color stream lifts absolute color into rotation and shear features. It is updated only through constrained linear maps, the invariant attention weights and gates, and type-preserving residual connections, so absolute color propagates through every layer without a sampled group axis. A color-sensitive readout combines the two streams, allowing the classifier to exploit color when it distinguishes classes. We prove layerwise equivariance for both backbones and derive conditions for recovering color transformations from the features. Since color symmetry is not universally beneficial, we also propose Equivariance Utility (EU), a training-free diagnostic that estimates from labeled data whether exploiting color symmetry is beneficial before training.

We evaluate Con-CEN against conventional and discrete color-equivariant baselines with Transformer and CNN backbones. Its features follow the predicted transformation exactly, whereas the discrete baseline is exact only at its sampled transformations. Under random HSV shifts, Con-CEN reduces classification error on five natural-image benchmarks, and it also reduces error under five common photographic adjustments that lie outside the modeled group. On unshifted images, the sign of centered EU anticipates whether color symmetry improves classification.
\section{Related work}
\paragraph{Group-Equivariant Networks.}
Convolutional networks are equivariant to 2D translations, allowing a single filter bank to recognize the same pattern at every spatial location. Group convolutions, steerable networks, and matrix-group layers extend equivariance to rotations, reflections, and general Lie groups by sharing or constraining operations through group representations~\citep{cohen2016group,dieleman2016exploiting,cohen2016steerable,worrall2017harmonic,weiler20183d,weiler2019steerable,bekkers2019b,finzi2020generalizing,finzi2021emlp,macdonald2022enabling}. A similar approach extends to Transformers through equivariant attention, which computes attention weights from quantities that respect the group action, so that content-dependent interactions between tokens transform consistently with the input~\citep{vaswani2017attention,dosovitskiy2021image,romero2021attention,xu20232,hutchinson2021lietransformer,fuchs2020se3}. Color transformations differ from these geometric symmetries because they leave every pixel in place and change only its value. Such value transformations are known as co-domain symmetries, and complex-valued networks handle them by encoding RGB images so that multiplication by a complex number corresponds to a hue shift~\citep{singhal2022co}. In either setting, combining equivariant features with invariant weights preserves how they transform~\citep{villar2021scalars,satorras2021n}. Equivariant attention and nonlinearities usually compute such weights from dot products and norms, which rotations leave unchanged. In our representation, however, saturation and value shifts act as shears, which change both. We therefore compute attention weights and gates from an invariant context stream and use them only to mix the equivariant color features.

\paragraph{Learning under Color Variation.}
Beyond their role as a symmetry, color transformations are a practical source of distribution shift that can degrade classification robustness~\citep{hendrycks2019benchmarking,afifi2019else,de2021impact} and can even serve as adversarial examples~\citep{hosseini2018semantic,shamsabadi2020colorfool}. A classifier should therefore be robust to these shifts while still exploiting color, which often carries discriminative cues~\citep{engilberge2017color}. Data augmentation improves robustness by diversifying training appearance, using general-purpose and robustness-oriented policies~\citep{cubuk2019autoaugment,cubuk2020randaugment,muller2021trivialaugment,hendrycks2020augmix,hendrycks2021manyfaces,wang2021augmax,hendrycks2022pixmix,modas2022prime}, style and frequency randomization~\citep{geirhos2018imagenet,xu2021fourier,zhou2021domain,xu2020robust,chen2021amplitude}, and color-specific perturbations such as color jitter, white-balance emulation, and Planckian jitter~\citep{krizhevsky2012imagenet,chen2020simple,afifi2019else,zini2023planckian}. Strong color augmentation, however, can remove cues that downstream tasks rely on~\citep{xiao2020should,zini2023planckian}. Color-invariant representations instead remove such variation by construction~\citep{geusebroek2001color,lengyel2021zero}, but they discard discriminative information whenever absolute color matters.

Equivariance offers an alternative by preserving color-dependent information under a structured transformation law. Color Equivariant Convolutions (CEConv)~\citep{lengyel2023color} share filters across hue rotations in RGB space, although these rotations can move colors outside the valid RGB gamut. Learning Color Equivariant Representations (LCER)~\citep{yang2025learning} instead works in hue, saturation, and luminance coordinates, but bounded saturation and luminance introduce boundary artifacts. $\mathbb{T}^{3}$-CEN~\citep{yang2026hypertoroidal} removes these artifacts by lifting the bounded intervals onto circles and retaining a covering phase, which yields an exact cyclic transformation law on the lifted space. Distinct lifted states may, however, render to the same color, so the transformation law depends on the retained phase. Con-CEN instead defines continuous, invertible, and monotone actions directly on bounded saturation and value, represented through shear matrices. This construction yields equivariance to continuous color transformations without covering phases or a discretized group.

\paragraph{Canonicalization and Color Retention.}
Canonicalization and frame averaging map an input to one or several reference frames so that an ordinary backbone can produce invariant or equivariant outputs~\citep{puny2022frame,kaba2023canonicalization}, although canonicalization can introduce discontinuities~\citep{dym2024frames}. Applied to color, however, processing only the canonical input discards absolute color, which can be discriminative. Con-CEN instead pairs invariant context from relative color with an equivariant stream that preserves absolute color throughout the backbone, and the readout uses this information according to the desired output symmetry.
\section{Background}
\begin{figure*}[t]
    \centering
    \includegraphics[width=0.85\textwidth]{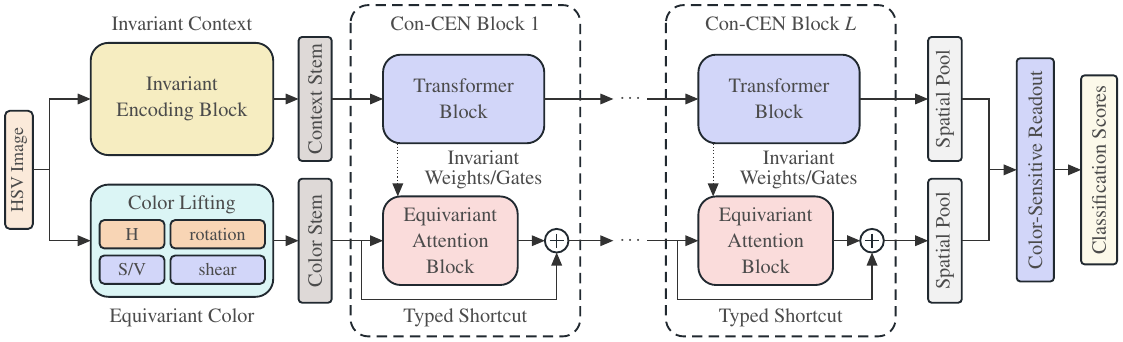}
    \caption{\textbf{Con-CEN architecture.} The HSV input produces invariant context through UCR or Gauge and absolute-color features through a rotation--shear lift. At every depth, the context block computes invariant attention weights or convolutional gates that control the typed color update $\mathcal M_\ell$. Type-preserving residual shortcuts propagate the color state between blocks. The two streams are pooled spatially and combined by a color-sensitive readout. Dashed arrows denote invariant control; the dashed enclosures repeat through all $L$ blocks.}
    \label{fig:framework}
\end{figure*}
\paragraph{Groups and Group Actions.}
A group is a set $G$ equipped with a binary operation $\cdot:G\times G\rightarrow G$ that is closed on $G$ and satisfies three properties, namely
\begin{itemize}[leftmargin=2em]
    \item Associativity, $\left(a\cdot b\right)\cdot c=a\cdot\left(b\cdot c\right)$ for all $a,b,c\in G$.
    \item Identity, an element $e\in G$ with $e\cdot a=a\cdot e=a$ for every $a\in G$.
    \item Inverse, an element $a^{-1}\in G$ for every $a\in G$ with $a\cdot a^{-1}=a^{-1}\cdot a=e$.
\end{itemize}
Product groups combine several groups by composing their components separately. A group action specifies how group elements transform a space $\mathcal{X}$ by assigning to each $g\in G$ a map $T_{g}:\mathcal{X}\rightarrow\mathcal{X}$ satisfying
\begin{equation}
    T_{e}\left(x\right)=x,\qquad T_{g}\left(T_{g'}x\right)=T_{gg'}x
    \label{eq:action-axioms}
\end{equation}
for every $x\in\mathcal{X}$. Composing group elements thus agrees with successively transforming the input, and $T_{g^{-1}}$ reverses $T_{g}$. Here $\mathcal{X}$ is an image space, and a global color action applies the same transformation at every pixel without moving spatial positions.
\paragraph{Representations and Equivariance.}
A linear representation describes how feature coordinates transform by assigning to each $g\in G$ an invertible matrix $\rho\left(g\right)$ satisfying
\begin{equation}
    \rho\left(e\right)=I,\qquad \rho\left(g\right)\rho\left(g'\right)=\rho\left(gg'\right)\label{eq:representation-axioms}
\end{equation}
for all $g,g'\in G$. Group convolutions commonly use representations that permute group-indexed features~\cite{cohen2016group}, and small matrix representations can also encode continuous transformations~\cite{finzi2021emlp}. A network $F$ is equivariant if every $g\in G$ and $x\in\mathcal{X}$ satisfy
\begin{equation}
    F(T_gx)=\rho(g)F(x).\label{eq:equivariance}
\end{equation}
Transforming the image before feature extraction therefore agrees with transforming its features afterward. Invariance is the special case $\rho\left(g\right)=I$.
\paragraph{Compatible Layers.}
A linear map $L$ that satisfies
\begin{equation}
    L\rho_{\mathrm{in}}\left(g\right)=\rho_{\mathrm{out}}\left(g\right)L
    \label{eq:intertwiner-condition}
\end{equation}
for every $g\in G$ is called an \emph{intertwiner} and preserves equivariance. If features $z_{j}$ transform under a common representation and the coefficients $a_{ij}$ are invariant, the weighted sum $\sum_{j}a_{ij}z_{j}$ transforms in the same way, since the transformation matrix passes through the sum. Intertwiners yield equivariant projections and convolution kernels, and invariant weighted sums yield equivariant attention. Nonlinearities must also respect the representation, which operations based on Euclidean norms generally fail to do when the representation does not preserve those norms.
\section{Method}\label{sec:method}
Continuous color-equivariant networks (Con-CEN) realize the equivariance framework reviewed above for color transformations that vary continuously and act nonlinearly on HSV coordinates. Hue shifts and log-odds shifts of saturation and value act on lifted color features as rotations and shears, and because shears are not unitary, normalization and nonlinearities are confined to an invariant context that encodes each pixel's color relative to the rest of the image. Transformer and CNN backbones use this context to update the equivariant color stream, and a color-sensitive readout combines the two streams, as illustrated in Figure~\ref{fig:framework}.
\subsection{HSV Group and Equivariant Representation}\label{sec:action}
An equivariant network requires an action of the symmetry group on its inputs and a representation of that group on its features, and this subsection constructs both for global color changes in HSV coordinates.
\paragraph{HSV Group Action.}
We define the color group $G=\T\times\R^2$, where $\T$ represents cyclic hue shifts and $\R^2$ represents independent shifts of saturation and value. Hue shifts wrap around the circle, whereas saturation and value lie in $[0,1]$, where direct translations would require clipping and break invertibility. We therefore translate their log-odds, which gives the action
\begin{gather}
    \tau_a(\xi) = \frac{e^a\xi}{1-\xi+e^a\xi},\label{eq:tau}\\
    (T_gx)_i = (h_i+\alpha\bmod1,\tau_a(s_i),\tau_b(v_i)),\label{eq:action}
\end{gather}
where $g=(\alpha,a,b)\in G$ is shared by all pixels of an image but may differ across images. Since $\logit\tau_a(\xi)=\logit\xi+a$ on $(0,1)$ and both endpoints stay fixed, successive shifts compose additively without leaving the interval. The action on saturation and value is therefore invertible and nonperiodic, and unlike the cyclic action of $\mathbb{T}^{3}$-CEN~\cite{yang2026hypertoroidal}, it requires no covering space.
\paragraph{Equivariant Lifting.}
Although invertible, the color action is nonlinear in the HSV coordinates, whereas the intertwiner condition in Eq.~\eqref{eq:intertwiner-condition} requires a linear representation. We therefore lift each pixel into features on which $G$ acts linearly. For a fixed scale $\lambda>0$ and $t\in\{S,V\}$, we define
\begin{gather}
    \psi_H=m_H(\cos2\pi h,\sin2\pi h),\label{eq:liftH}\\
    \psi_t=(\lambda m_t\logit x_t,m_t),\label{eq:lift}
\end{gather}
where $m_H=\ind_{s>0,v>0}$ marks pixels with observable hue and $m_t=\ind_{0<x_t<1}$ marks interior values of $x_S=s$ and $x_V=v$. Hue becomes a point on the unit circle, and saturation and value become scaled log-odds paired with a homogeneous coordinate. At the endpoints, the masks set $\psi_{t}$ to zero without evaluating infinite logits, and separate indicators in the invariant context retain which endpoint each pixel occupies, with black pixels assigned $s=0$ as in the RGB-to-HSV conversion. In these coordinates, a hue shift rotates $\psi_{H}$, and the homogeneous coordinate turns each log-odds shift into a shear of $\psi_{t}$, so the lifted features satisfy $\psi(T_gx)=\rho(g)\psi(x)$ with
\begin{gather}
    \rho_H(\alpha)=
    \begin{pmatrix}
    \cos2\pi\alpha&-\sin2\pi\alpha\\
    \sin2\pi\alpha&\cos2\pi\alpha
    \end{pmatrix},\label{eq:rhoH}\\
    \rho_t(q)=\begin{pmatrix}1&\lambda q\\0&1\end{pmatrix},\label{eq:rho}
\end{gather}
where $q=a$ for $S$ and $q=b$ for $V$. Equivariant layers must therefore use color projections that intertwine $\rho$. Normalization and componentwise nonlinearities do not commute with $\rho$, and since the shear is not unitary, their norm-based variants are not equivariant either, so Con-CEN restricts them to the invariant context.
\subsection{Invariant Context Encoding}
Since the color action applies the same transformation to every pixel, the invariant context removes it by describing each pixel's color relative to references computed from the same image. For saturation and value, the reference is the mean log-odds over interior pixels. With $\ell_{t,i}=\logit x_{t,i}$ on the interior and zero elsewhere, we define
\begin{align}
    \mu_t&=\frac{\sum_i m_{t,i}\ell_{t,i}}
    {\max(1,\sum_i m_{t,i})},\label{eq:mean}\\
    \widetilde\ell_{t,i}&=m_{t,i}(\ell_{t,i}-\mu_t).\label{eq:center}
\end{align}
A log-odds shift moves every interior $\ell_{t,i}$ and $\mu_{t}$ by the same amount, so the centered log-odds $\widetilde\ell_{t,i}$ are invariant. Together with the four endpoint indicators and the hue-validity mask $m_{H}$, they form seven invariant channels $u_i$.

Hue follows the same principle, with phase in place of log-odds. Let $z_i=m_{H,i}e^{2\pi\ii h_i}$. Using fixed spatial weights $w_{kj}\geq0$ with $\sum_jw_{kj}=1$, we construct $R$ regional references and relate every pixel to each of them through
\begin{align}
    \zeta_k&=\sum\nolimits_jw_{kj}z_j,\label{eq:reference}\\
    r_{ik}&=z_i\conj{\zeta_k},\label{eq:relation}\\
    E_R(x)_i&=[u_i,\{\Repart r_{ik},\Impart r_{ik}\}_{k=1}^R].\label{eq:relations}
\end{align}
A hue shift multiplies every $z_{j}$, and hence every $\zeta_{k}$, by the same phase, which cancels in $r_{ik}$. Our unnormalized color relations encoder (\UCRModel) avoids dividing by reference magnitudes that can be small, and with $R=4$ it yields 15 invariant channels. We also evaluate a \GaugeModel{} variant, detailed in Appendix~\ref{app:context}, that instead normalizes a single global hue reference, with both encoders satisfying $E(T_gx)=E(x)$.
\subsection{Color-Equivariant Backbones}
Con-CEN uses a Transformer as its primary backbone and a CNN variant for fair comparison with existing color-equivariant CNNs. Both are built from the same equivariant linear maps and differ in how the invariant context controls the color stream, through attention weights and gates in the Transformer and through local gates in the CNN. The same layerwise equivariance guarantee and color-sensitive readout apply to both.
\paragraph{Equivariant Linear Maps.}
Within each color type, a linear map must commute with the corresponding representation in Eqs.~\eqref{eq:rhoH} and~\eqref{eq:rho}. For features written as coordinate pairs $(y_1,y_2)$ and learned matrices $A_t$ and $B_t$ of each color type, the within-type intertwiners for hue and for $t\in\{S,V\}$
\begin{gather}
    L_H(y_1,y_2)=(A_Hy_1-B_Hy_2,\;B_Hy_1+A_Hy_2),\label{eq:intertwinerH}\\
    L_t(y_1,y_2)=(A_ty_1+B_ty_2,\;A_ty_2).\label{eq:intertwiner}
\end{gather}
Every color projection in both backbones uses these type-preserving maps and carries no unrestricted bias.
\paragraph{Equivariant Transformer.}
The Transformer backbone tokenizes both streams. An ordinary patch projection maps $E(x)$ to invariant tokens $U_0\in\R^{N\times d}$, and type-preserving projections map the lifted colors to $Z_{0,t}\in\R^{N\times c\times2}$ for each color type $t\in\{H,S,V\}$. The invariant tokens pass through a standard Transformer, and spatial position embeddings are added only to this stream. At each layer, the updated context $U_{n+1}$ supplies the queries, keys, and gates of the color stream,
\begin{gather}
    (Q_t,K_t)=W_{QK,t}\mathrm{LN}(U_{n+1})+b_{QK,t},\label{eq:contextqk}\\
    \gamma_t=\sigma(W_{\gamma,t}\mathrm{LN}(U_{n+1})
    +b_{\gamma,t}),\label{eq:gate}
\end{gather}
where each color type uses queries and keys of width $2c$ and shares each gate within a coordinate pair. The color features of each type are updated by
\begin{gather}
    P_t=\softmax(Q_tK_t^\mathsf{T}/\sqrt{2c}),\label{eq:attn}\\
    Z_{n+1,t}=Z_{n,t}+\mathrm{DropPath}
    \{\gamma_t\odot L_t^{\rm out}
    (P_tL_t^{\rm val}(Z_{n,t}))\}.\label{eq:colorblock}
\end{gather}
The attention weights and pair-shared gates are invariant, and the value and output projections intertwine $\rho$, so each update preserves the color action without normalization or componentwise nonlinearities on the color features.
\paragraph{Equivariant CNN.}
Prior color-equivariant networks are convolutional~\citep{lengyel2023color,yang2025learning,yang2026hypertoroidal}, so we also build a CNN from the same components to compare against them in their native architecture. An invariant ResNet-18 processes the context and generates pair-shared local gates in place of attention weights, while the color stream uses convolutions built from the intertwiners in Eqs.~\eqref{eq:intertwinerH} and~\eqref{eq:intertwiner}. The residual-block equations and implementation details appear in Appendix~\ref{app:cnnarchitecture}.
\paragraph{Equivariance Guarantee.}
The equivariant projections, invariant attention weights and gates, and type-preserving residual connections make both the Transformer and CNN backbones equivariant at every layer, as shown in Appendix~\ref{app:layerwise}.
\begin{proposition}[Layerwise color equivariance]\leavevmode
\label{thm:layerwise}
In real arithmetic, the block features $F_{n}=\left(U_{n},Z_{n}\right)$ satisfy
\begin{gather}
    F_n(T_gx)=\rho_{\rm full}(g)F_n(x),\label{eq:layerwise}\\
    \rho_{\rm full}=\mathrm{id}_U\oplus\rho_H^{\oplus c}
    \oplus\rho_S^{\oplus c}\oplus\rho_V^{\oplus c},\label{eq:rhofull}
\end{gather}
for all learned weights, given color maps of the form in Eqs.~\eqref{eq:intertwinerH} and~\eqref{eq:intertwiner} and DropPath masks coupled between $x$ and $T_gx$ during training.
\end{proposition}
\paragraph{Prediction Head.}
Both backbones end with spatial averaging, which yields pooled features $\bar U$ and $\bar Z$. The classifier combines invariant context with absolute color through
\begin{equation}
    f(x)=W_U\bar U+b_U+
    W_Z\tanh(\mathrm{vec}\,\bar Z).
    \label{eq:readout}
\end{equation}
The tanh and unrestricted weights act only in this readout, so the classifier can exploit absolute color while every backbone feature retains its transformation law. Setting $W_Z=0$ recovers a context-only classifier.
\section{Experiments}\label{sec:experiments}
Con-CEN is constructed to be exactly equivariant to continuous hue, saturation, and value transformations while keeping absolute color information available. We evaluate these properties against conventional and discrete color-equivariant networks under color variation that departs progressively from the modeled group action. Measurements on the feature maps test the predicted transformation law directly. Classification experiments assess whether exact equivariance yields robustness to shifts within the group, to changes acquired in real data, and to transformations outside the group. Since color symmetry is not universally beneficial, we also propose Equivariance Utility (EU), a training-free estimate of when imposing the symmetry improves performance.
\subsection{Equivariance Under Continuous Color Shifts}
\begin{figure}[t]
    \centering
    \includegraphics[width=\linewidth]{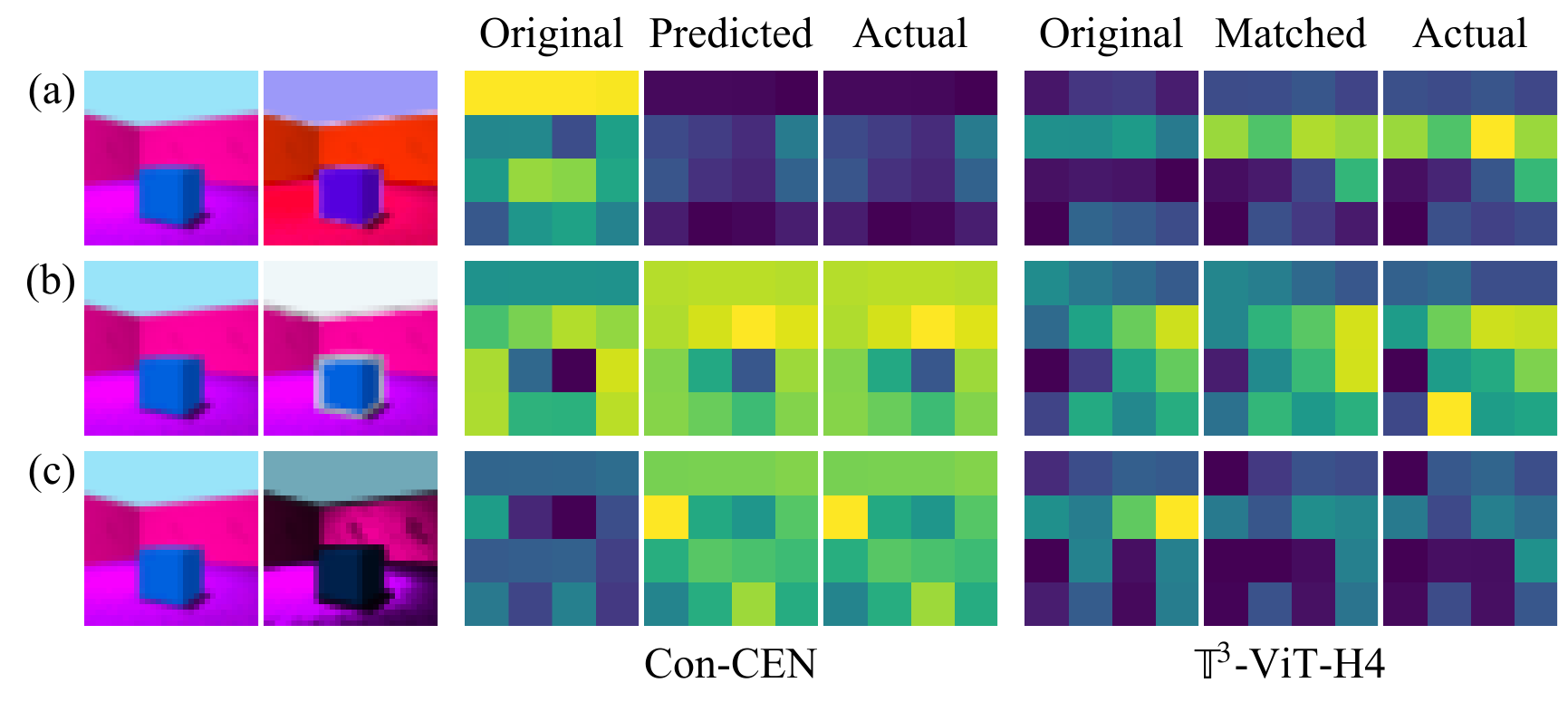}
    \caption{\textbf{Feature maps under continuous color shifts.} A 3D Shapes image under \textbf{(a)} a $49.32^\circ$ hue shift, between the $90^\circ$ samples of $\mathbb{T}^{3}$-ViT-H4, and log-odds shifts of $-\log 16$ in \textbf{(b)} saturation and \textbf{(c)} value. Each triplet shows the original, predicted (Con-CEN-\GaugeModel{}) or best-matched ($\mathbb{T}^{3}$-ViT), and actual features. Only Con-CEN's actual features match its prediction.}
    \label{fig:HTCNN_FeatureMap}
\end{figure}
\begin{figure}[b]
    \centering
    \includegraphics[width=\linewidth]{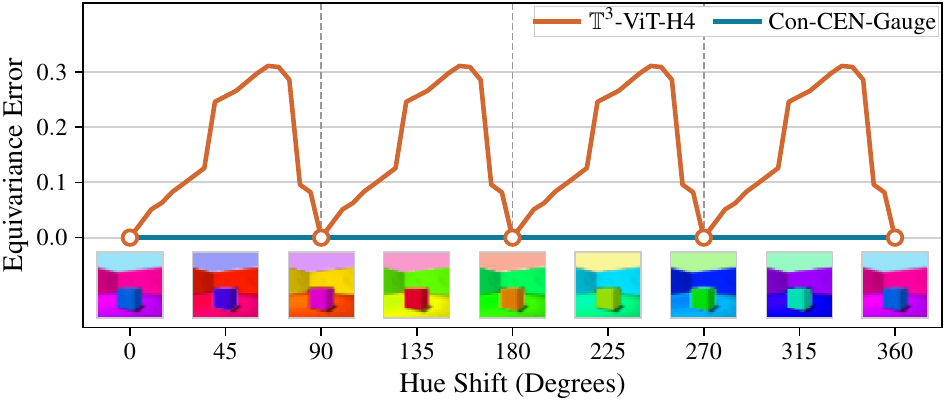}
    \caption{\textbf{Equivariance error across hue shifts.} Relative equivariance error of Con-CEN-\GaugeModel{} and $\mathbb{T}^{3}$-ViT-H4 at $5^\circ$ intervals, with dashed lines at the samples of $\mathbb{T}^{3}$-ViT-H4. $\mathbb{T}^{3}$-ViT-H4 is exact only at these samples, while Con-CEN stays at machine precision.}
    \label{fig:HTCNN_Eq_Error}
\end{figure}
\begin{table*}[b]
    \vspace{0.1in}
    \addtocounter{table}{1}
    \centering
    \caption{\textbf{Generalization to random HSV shifts.} Classification error (\%) of Transformer models on five natural-image benchmarks under random HSV shifts, as mean (standard deviation) over three training seeds. Con-CEN attains the lowest error on every benchmark, ahead of both color augmentation and the discrete baseline.}
    \renewcommand{\arraystretch}{0.9}
    \small
    \begin{tabular}{@{}lccccc@{}}
    \toprule
    Transformer & STL-10 & CIFAR-10 & CIFAR-100 & Caltech101 & Tiny ImageNet\\
    \midrule
    RGB ViT &54.23 (0.38)&28.72 (0.53)&61.70 (0.25)&43.82 (1.14)&72.66 (0.54)\\
    RGB ViT + Jitter &44.55 (1.02)&21.88 (0.48)&47.87 (0.77)&32.95 (0.57)&61.01 (0.29)\\
    RGB ViT + Planckian &46.21 (1.14)&24.66 (0.56)&55.78 (0.70)&33.72 (0.57)&69.18 (0.24)\\
    $\mathbb{T}^{3}$-ViT-H4 & 39.69 (0.18) & 17.10 (0.64) & 43.43 (0.38) & 32.18 (0.42) & 59.98 (0.42)\\
    $\mathbb{T}^{3}$-ViT-S4 & 49.68 (0.58) & 24.60 (0.41) & 58.76 (0.26) & 39.31 (0.81) & 72.73 (0.02)\\
    $\mathbb{T}^{3}$-ViT-V4 & 50.05 (0.50) & 23.90 (0.36) & 56.86 (0.18) & 39.11 (0.13) & 69.74 (0.29)\\
    Con-CEN-Gauge & \textbf{36.50 (0.23)} & \underline{\smash{7.13 (0.55)}} & \underline{\smash{28.58 (0.32)}} & \underline{\smash{30.30 (0.22)}} & \underline{\smash{44.87 (0.48)}}\\
    Con-CEN-UCR & \underline{\smash{36.65 (0.13)}} & \textbf{6.53 (0.13)} & \textbf{27.36 (0.40)} & \textbf{28.34 (0.54)} & \textbf{43.68 (0.29)}\\
    \bottomrule
    \end{tabular}
    \label{tab:ConCEN_HSL}
\end{table*}
We measure equivariance by transforming an input image and comparing its features with a prediction formed from the features of the original. For Con-CEN, Proposition~\ref{thm:layerwise} provides this prediction in closed form, since the block features of every layer transform by $\rho_{\rm full}(g)$ under the color action of any $g\in G$. Dropping the layer index, we compare $F(T_gx)$ with the prediction $\widetilde F_g(x)$ through the equivariance error
\begin{equation}
 \Delta(g,x)=\frac{\|F(T_gx)-\widetilde F_g(x)\|_{\rm F}}{\max\{\|\widetilde F_g(x)\|_{\rm F},10^{-12}\}},\label{eq:equivariance_audit_relative}
\end{equation}
where $\widetilde F_g(x)=\rho_{\rm full}(g)F(x)$ for Con-CEN. The discrete baseline, $\mathbb{T}^{3}$-ViT, adapts the lifting of $\mathbb{T}^{3}$-CEN~\citep{yang2026hypertoroidal} to the same Transformer, and its features transform by cyclic permutations along the sampled group axis. We therefore grant it the best-fitting cyclic permutation
\begin{gather}
    P^\star=\arg\min_{P\in\mathcal P_M}\|F(T_gx)-PF(x)\|_{\rm F},\\
    \widetilde F_g(x)=P^\star F(x),\label{eq:equivariance_audit_alignment}
\end{gather}
where $\mathcal P_M$ is the set of cyclic permutations of its $M$ sampled elements. Both models are thus evaluated under the same continuous color action.

Figure~\ref{fig:HTCNN_FeatureMap} applies a hue shift and log-odds shifts of saturation and value separately to a 3D Shapes image~\citep{burgess2018shapes}, with the hue shift chosen to fall between the samples of $\mathbb{T}^{3}$-ViT-H4. The actual features of Con-CEN-\GaugeModel{} coincide with its prediction under all three shifts, whereas the best cyclic match of $\mathbb{T}^{3}$-ViT leaves visible discrepancies. Figure~\ref{fig:HTCNN_Eq_Error} traces the hue case across the full circle at $5^\circ$ intervals. The error of Con-CEN stays at the level of floating-point round-off throughout, with a mean of $1.5\times10^{-15}$, so its only departure from Proposition~\ref{thm:layerwise} is numerical. The error of $\mathbb{T}^{3}$-ViT-H4 vanishes only at multiples of $90^\circ$, where the shift coincides with one of its four samples, and rises between them, with a mean of $0.165$ over the sweep. Finer sampling would move these gaps without removing them, since a discrete group is exact only at the transformations it samples.
\subsection{Robustness to Color Shifts}
The gaps between the samples of the discrete baseline matter for recognition only if test colors fall within them. We evaluate robustness under shifts drawn from the color group, with models trained on clean and tested on shifted images.
\paragraph{Controlled Hue and Saturation Shifts.}
Following the protocol of~\citep{yang2025learning,yang2026hypertoroidal}, models are trained on 3D Shapes~\citep{burgess2018shapes} with a restricted range of hues and the original saturation, and are tested under hue and saturation shifts applied either to the whole scene or to a single scene component, as detailed in Appendix~\ref{app:dataset_3d_hue}. As shown in Table~\ref{tab:exp_hue_sat_shift}, both equivariant models remove these shifts almost entirely, whereas the RGB ViT fails under every out-of-distribution setting. Since only one channel moves at a time, a single-channel discrete model suffices here, so this controlled test separates equivariant from conventional networks but not continuous from discrete ones. The protocol leaves value unchanged, which are examined through acquired lighting variation later.
\paragraph{Random HSV Shifts on Natural Images.}
\begin{table}[t]
    \centering
    \addtocounter{table}{-2}
    \caption{\textbf{Generalization to hue and saturation shifts.} Classification errors on the 3D Shapes dataset are reported. The models are evaluated under in-distribution (A/A), global hue out-of-distribution (A/B), local hue out-of-distribution (A/C),global saturation out-of-distribution (A/D),and local saturation out-of-distribution (A/E) test settings. Con-CEN achieves improved performance compared to $\mathbb{T}^{3}$-ViT and RGB ViT. Details on dataset and training can be found in Appendix~\ref{app:dataset_3d_hue}.}
    \renewcommand{\arraystretch}{0.9}
    \setlength{\tabcolsep}{4pt}
    \begin{tabular}{lccccc}
    \toprule
    Network & A/A & A/B & A/C & A/D & A/E\\ 
    \midrule
    RGB ViT &0.02 &66.69 &37.60 &48.25 & 31.01 \\
    $\mathbb{T}^{3}$-ViT &\textbf{0.00} &\textbf{0.00}&\underline{\smash{0.07}}  &\underline{\smash{0.03}}&\underline{\smash{0.04}}\\
    Con-CEN &\textbf{0.00} &\textbf{0.00} &\textbf{0.00}  &\textbf{0.00} &\textbf{0.00}  \\
    \bottomrule                          
    \end{tabular}
    \label{tab:exp_hue_sat_shift}
\end{table}
\begin{table*}[t]
    \centering
    \addtocounter{table}{1}
    \caption{\textbf{Comparison against color-equivariant CNNs.} Classification error (\%) of the Con-CEN CNN variant, ResNet-18 baselines, and the published $\mathbb{T}^{3}$-CEN under the random HSV shifts of Table~\ref{tab:ConCEN_HSL}, as mean (standard deviation) over three training seeds. The advantage of Con-CEN carries over to the architecture of prior work, with narrow margins over $\mathbb{T}^{3}$-CEN-H4 on STL-10 and Caltech101.}
    \renewcommand{\arraystretch}{0.9}
    \small
    \begin{tabular}{@{}lccccc@{}}
    \toprule
    CNN & STL-10 & CIFAR-10 & CIFAR-100 & Caltech101 & Tiny ImageNet\\
    \midrule
    ResNet-18 &37.19 (0.66) &9.92 (0.12)& 43.62 (0.38)&40.00 (0.24)&54.83 (0.05)\\
    ResNet-18 + Jitter &27.68 (0.99)&7.85 (0.02)&35.99 (0.04)&30.34 (0.34)&46.94 (0.02)\\
    ResNet-18 + Planckian &30.99 (0.21)&9.27 (0.01)&40.96 (0.07)&32.44 (0.41)&53.48 (0.18)\\
    $\mathbb{T}^{3}$-CEN-H4 &\underline{\smash{21.80 (0.40)}}&6.45 (0.06)&30.46 (0.50)&\underline{\smash{23.63 (0.09)}}&46.73 (0.21)\\
    $\mathbb{T}^{3}$-CEN-S4 &22.76 (2.61)&9.08 (0.11)&40.69 (0.83)&27.47 (0.49)&55.01 (0.10)\\
    $\mathbb{T}^{3}$-CEN-V4 &23.64 (1.44)&8.58 (0.07)&39.11 (0.92)&25.10 (0.21)&53.45 (0.25)\\
    Con-CEN-Gauge &\textbf{21.04 (0.23)}&\textbf{4.11 (0.04)}&\underline{\smash{28.50 (0.10)}}&\textbf{23.45 (0.14)}&\underline{\smash{34.09 (0.05)}}\\
    Con-CEN-UCR &21.85 (0.05)&\underline{\smash{4.25 (0.05)}}&\textbf{22.37 (0.13)}& 24.47 (0.19)&\textbf{33.84 (0.09)}\\
    \bottomrule
    \end{tabular}
    \label{tab:ConCEN_CNN}
\end{table*}
On STL-10~\citep{coates2011analysis}, CIFAR-10/100~\citep{krizhevsky2009learning}, Caltech101~\citep{feifei2004caltech}, and Tiny ImageNet~\citep{le2015tiny}, each test image receives a hue shift drawn uniformly over the circle and saturation and value log-odds shifts drawn independently from $[-\log 4,\log 4]$. Every channel therefore moves at once, by amounts that generally fall between the samples of a discrete group. We compare against an RGB ViT~\citep{dosovitskiy2021image} trained without augmentation, with color jitter~\citep{chen2020simple}, or with Planckian jitter~\citep{zini2023planckian}, and against $\mathbb{T}^{3}$-ViT. A joint discrete group over all three channels exceeds GPU memory, so each $\mathbb{T}^{3}$-ViT samples a single channel, with its suffix naming the channel and the number of samples, while Con-CEN covers all three channels with less than 0.3\% additional FLOPs, as reported in \ref{apx:training_expense}. As shown in Table~\ref{tab:ConCEN_HSL}, Con-CEN reduces error relative to every baseline on all five benchmarks, and color augmentation narrows the gap for the RGB ViT without closing it. This pattern is consistent with the construction of the discrete baseline, which is equivariant in one channel and only at its samples, whereas these shifts move every channel by continuous amounts.
\paragraph{Extension to CNNs.}
The CNN variant compares Con-CEN with prior color-equivariant networks in their native convolutional architecture, using the same protocol against ResNet-18~\citep{he2016deep} baselines and the published $\mathbb{T}^{3}$-CEN~\citep{yang2026hypertoroidal}. Comparisons are made within each backbone, since ViTs trained from scratch on datasets of this size trail CNNs~\citep{dosovitskiy2021image}. As shown in Table~\ref{tab:ConCEN_CNN}, a Con-CEN variant again attains the lowest error on every benchmark, with clear margins over $\mathbb{T}^{3}$-CEN-H4 on CIFAR-10, CIFAR-100, and Tiny ImageNet and narrow ones on STL-10 and Caltech101, where the published network remains competitive. Each of these shifts applies one group element uniformly to every pixel, whereas lighting and staining differences in acquired images arise from shading, tissue processing, and image acquisition, and therefore match a global HSV shift only approximately.
\subsection{Robustness to Real-World Color Variation}
\paragraph{Lighting Variation.}
\begin{table}[b]
    \centering
    \caption{\textbf{Generalization to luminance shifts.} Classification error (\%) on SmallNORB under medium (A/A), low (A/B), and bright (A/C) lighting, with models trained under medium lighting. Con-CEN attains the lowest error under every lighting condition.}
    \renewcommand{\arraystretch}{0.9}
    \setlength{\tabcolsep}{4pt}
    \small
    \begin{tabular}{lccc}
    \toprule
    Network & A/A & A/B & A/C  \\ 
    \midrule
    RGB ViT &10.46 (4.69)  &8.83 (2.78)&22.19 (0.53) \\
    $\mathbb{T}^{3}$-ViT-L4 &37.30 (3.68) &31.81 (3.59)  &37.62 (3.85)   \\
    $\mathbb{T}^{3}$-ViT-L8 &26.95 (5.24)  &22.14 (3.61) &28.02 (6.36)  \\
    $\mathbb{T}^{3}$-ViT-L16 &28.87 (6.22)  &24.41 (4.39)  &30.59 (5.82)   \\
    Con-CEN-Gauge &\textbf{5.74 (0.66)} &\underline{\smash{4.50 (0.65)}}&\textbf{18.48 (0.32)}   \\
    Con-CEN-UCR&\underline{\smash{5.77 (0.42)}} & \textbf{4.33 (0.50)} &\underline{\smash{18.74 (0.75)}}  \\
    \bottomrule
    \end{tabular}
    \label{tab:exp_lum_shift_smallnorb}
\end{table}
SmallNORB~\citep{lecun2004learning} contains grayscale photographs of 50 toy objects from five categories under six lighting conditions. Following the lighting protocol of~\citep{yang2026hypertoroidal}, models are trained under medium lighting and tested under medium (A/A), low (A/B), and bright (A/C) lighting, as detailed in \ref{apx:dataset_norb}. Because the images are grayscale, lighting changes act only on value, but they alter shading across each image rather than shifting every pixel by the same log-odds. The discrete baselines lift luminance, which coincides with value on grayscale images, at 4, 8, or 16 samples. As shown in Table~\ref{tab:exp_lum_shift_smallnorb}, Con-CEN attains the lowest error under all three lighting conditions, including the in-distribution condition.
\paragraph{Stain Variation Across Hospitals.}
Camelyon17~\citep{bandi2018detection} contains patches of lymph-node tissue from five hospitals, where differences in tissue processing and image acquisition shift the color of the hematoxylin and eosin stain, mainly in hue and saturation. Following the WILDS protocol~\citep{koh2021wilds}, models are trained on three hospitals and tested on a held-out one, with errors averaged over five training seeds. As shown in Table~\ref{tab:exp_lum_shift_camelyon}, Con-CEN reduces error relative to both the RGB ViT and the discrete baselines. Lighting moves value and staining moves hue and saturation, so both datasets remain close to the color group.
\begin{table}[b]
    \centering
    \caption{\textbf{Generalization to stain variation.} Classification error (\%) on Camelyon17 for a hospital held out from training. Con-CEN attains the lowest error.}
    \renewcommand{\arraystretch}{0.9}
    \setlength{\tabcolsep}{4pt}
    \small
    \begin{tabular}{lccccc}
        \toprule
        \multirow{2}{*}{} & \multirow{2}{*}{RGB ViT} & \multicolumn{2}{c}{$\mathbb{T}^{3}$-ViT} & \multicolumn{2}{c}{Con-CEN} \\
        \cmidrule(lr){3-4} \cmidrule(lr){5-6}
        & & L8 & L16 & Gauge & UCR \\
        \midrule
        Error & 19.57 & 23.19 & 20.05 & \textbf{7.82} & \underline{\smash{8.29}} \\
        \bottomrule
    \end{tabular}
    \label{tab:exp_lum_shift_camelyon}
\end{table}
Across all of these experiments, the color difference between training and test images is a nuisance that the symmetry is meant to remove, which leaves open whether the symmetry helps when test images are unshifted.
\subsection{When Is Color Symmetry Useful?}
\label{sec:EU}
On unshifted images, color symmetry may hurt when absolute color carries discriminative information~\citep{yang2026hypertoroidal}. As shown in Table~\ref{tab:ConCEN_EU}, Con-CEN reduces error on CIFAR-10, CIFAR-100, and SmallNORB but trails the RGB ViT on STL-10, even though its readout can exploit absolute color through Eq.~\eqref{eq:readout}. Whether the symmetry helps therefore depends on the data, and EU estimates this dependence before any network is trained. Application details are given in Appendix~\ref{app:EUimp}.
\paragraph{Training-Free Equivariance Utility.}
EU compares the nearest-neighbor classification error with and without orbit alignment, using fixed HSV descriptors, and its threshold at $1/2$ follows from a finite-sample analysis of invariance~\citep{elesedy2021benefit} given in Appendix~\ref{app:fsu-proofs}. With $p_{\rm raw}$ and $p_{\rm orb}$ the class-vote probabilities of a $k$-nearest-neighbor predictor under raw and orbit-aligned distances and $p_\omega=(1-\omega)p_{\rm raw}+\omega p_{\rm orb}$ their mixture, we compare zero--one risks through
\begin{equation}
    J_{01}(\omega)=
    \frac{R_{01}(p_{\rm raw})}
    {R_{01}(p_{\rm raw})+R_{01}(p_\omega)},
    \label{eq:proxy}
\end{equation}
where $R_{01}$ is the observed zero-one risk on a disjoint labeled query set. Define $\mathrm{EU}=J_{01}(0.3)$ with a fixed mixing weight, and show $\mathrm{EU}-0.5$, whose positive values favor orbit-aligned neighborhoods and negative values favor raw color.
\paragraph{Agreement with Classification Error.}
\begin{table}[t]
    \centering
    \caption{\textbf{Equivariance Utility and color symmetry.} Centered EU and classification error (\%) of the RGB ViT and Con-CEN-\GaugeModel{} on unshifted test images and on the shifted tasks of the preceding subsections. The sign of EU matches whether Con-CEN improves on the RGB ViT in every row.}
    \setlength{\tabcolsep}{4pt}
    \small
    \renewcommand{\arraystretch}{0.9}
    \begin{tabular}{@{}lccc@{}}
    \toprule
    & EU$-0.5$ & RGB ViT & Con-CEN\\
    \midrule
    \multicolumn{4}{@{}l}{\textit{Unshifted}}\\
    STL-10 &$-0.0006$ &\textbf{29.67} &31.91\\
    CIFAR-10 &$+0.0026$ &9.64 &\textbf{6.54}\\
    CIFAR-100 &$+0.0019$ &27.16 &\textbf{26.48}\\
    SmallNORB &$+0.0360$ &10.46 &\textbf{5.74}\\
    Tiny ImageNet &$+0.0001$ &42.43 &\textbf{42.42}\\
    \midrule
    \multicolumn{4}{@{}l}{\textit{Shifted}}\\
    3D Shapes &$+0.0609$ &66.69 &\textbf{0.00}\\
    SmallNORB (low) &$+0.0283$ &8.83 &\textbf{4.50}\\
    SmallNORB (bright) &$+0.0311$ &22.19 &\textbf{18.48}\\
    Camelyon17 &$+0.0074$ &19.57 &\textbf{7.82}\\
    \bottomrule
    \end{tabular}
    \label{tab:ConCEN_EU}
\end{table}
The sign of EU in Table~\ref{tab:ConCEN_EU} matches the effect of color symmetry on every unshifted dataset. It is negative for STL-10 and positive for all else, with SmallNORB showing both the largest EU and the largest gain, and it is close to zero on Tiny ImageNet, where the two models nearly tie. EU is also positive on every shifted task, consistent with the gains of Con-CEN.
\subsection{Generalization to Photographic Adjustments}
\label{sec:photo_equi}
\begin{figure}[t]
    \centering
    \includegraphics[width=0.8\linewidth]{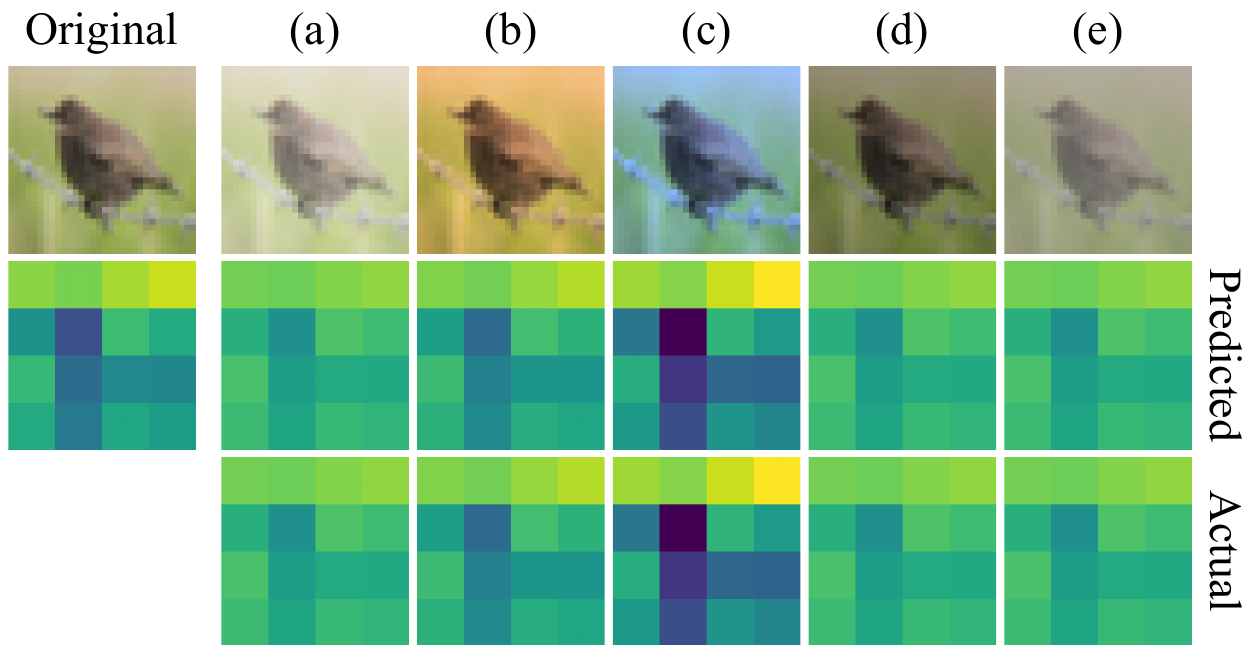}
    \caption{\textbf{Feature maps under global photometric transformations.} The rows show images and feature maps under \textbf{(a)} gamma with $\gamma=0.5$, \textbf{(b)} warm white balance, \textbf{(c)} Planckian gains, \textbf{(d)} exposure at $-1$ EV, and \textbf{(e)} contrast with $a=0.5$.}
    \label{fig:photometric-equivariance}
\end{figure}

\begin{table}[b]
    \centering
    \caption{\textbf{Generalization to photographic adjustments.} Classification error (\%) on CIFAR-10 under on additional photometric transformations. Con-CEN is most accurate under every adjustment except Planckian gains, where Planckian augmentation leads.}
    \setlength{\tabcolsep}{3.5pt}
    \renewcommand{\arraystretch}{0.9}
    \small
    \begin{tabular}{@{}lccccc@{}}
    \toprule
    Network & Exp. & Contr. & Gamma & WB & Planck.\\
    \midrule
    RGB ViT &11.69 &10.82 &11.93 &13.30 &22.00\\
    \quad + Jitter &10.85 &10.58 &11.31 &12.81 &20.22\\
    \quad + Planckian &11.08 &10.42 &11.45 &9.96 &\textbf{10.09}\\
    $\mathbb{T}^{3}$-ViT-H4 &12.91 &12.06 &13.22 &15.07 &23.41\\
    $\mathbb{T}^{3}$-ViT-S4 &11.58 &11.00 &11.88 &13.36 &19.29\\
    $\mathbb{T}^{3}$-ViT-V4 &11.39 &10.58 &11.04 &12.52 &20.75\\
    Con-CEN-Gauge &\underline{\smash{8.40}} &\underline{\smash{8.23}} &\underline{\smash{6.79}} &\underline{\smash{9.48}} &14.19\\
    Con-CEN-\UCRModel{} &\textbf{7.75} &\textbf{7.49} &\textbf{6.22} &\textbf{8.67} &\underline{\smash{12.87}}\\
    \bottomrule
    \end{tabular}
    \label{tab:ConCEN_photographic}
\end{table}
Exposure, contrast, gamma, white balance, and Planckian gains~\citep{zini2023planckian} act on intensities directly and therefore lie outside the color group. We apply each to the CIFAR-10 test set, as detailed in Appendix~\ref{app:dataset_photoadjust}. As shown in Table~\ref{tab:ConCEN_photographic}, Con-CEN attains the lowest error under the first four, while under Planckian gains it ranks second to Planckian jitter, which sees the test transform during training.
\paragraph{Generality of Construction.}
Each adjustment acts by positive scaling in suitable color coordinates, so the same construction applies, with an invariant context formed by normalizing these coordinates by a magnitude that scales with them and a color stream that carries them. As shown in Figure~\ref{fig:photometric-equivariance}, the predicted and actual feature maps of the resulting variants agree under all five adjustments, with a maximum relative feature map error of $6.2\times10^{-16}$.
\paragraph{Exposure.}
In linear RGB, an exposure change of $e$ stops acts by $\bigl(T_e x\bigr)_c = 2^e x_c$, which scales all three color types by the same factor.
\paragraph{Contrast.}
With $\mu(x)$ the mean grayscale intensity of the image, a contrast factor $a>0$ acts by $\bigl(T_a x\bigr)_c = \mu(x) + a\bigl(x_c-\mu(x)\bigr)$. Since $\mu(T_ax)=\mu(x)$, the centered coordinates $u_c=x_c-\mu(x)$ scale by $a$, so the context retains the mean and the color stream carries $u_c$.
\paragraph{Gamma.}
In encoded RGB, a gamma exponent $\gamma>0$ acts on each channel $c$ by $\bigl(T_\gamma x\bigr)_c = x_c^\gamma$. At positive intensities, $u_c=\log x_c$ is multiplied by $\gamma$, while zero intensities remain fixed and are recorded by a mask in the context.
\paragraph{White-Balance.}
Positive gains $g=(g_r,g_g,g_b)$ act on each channel $c\in\{r,g,b\}$ of encoded RGB by $\bigl(T_g x\bigr)_c = g_c x_c$, so each channel intensity transforms by its own gain.
\paragraph{Planckian Gains.}
For blackbody coefficients $k(\tau)=(k_r(\tau),k_g(\tau),k_b(\tau))$ at color temperature $\tau$, the gains
\begin{equation}
    g(\tau) = \left(\frac{k_r(\tau)}{k_g(\tau)},\,1,\, \frac{k_b(\tau)}{k_g(\tau)}\right)
\end{equation}
form a family of white-balance scalings, so the same representation applies~\citep{zini2023planckian}.
\section{Conclusion}
We introduced Con-CEN, a continuous color-equivariant network that represents hue and log-odds shifts as rotations and shears, so that every layer is provably equivariant without sampling a color group. An invariant context stream controls the color features, and a color-sensitive readout lets the classifier exploit absolute color. Experiments confirmed the predicted feature transformation to machine precision and showed improved recognition under HSV shifts, real-world color variation, and photographic adjustments, while EU anticipated when color symmetry helps. These results support continuous color structure as an alternative to sampled color groups in visual recognition.
\paragraph{Limitations.}
Con-CEN models color change as a single global group action, so spatially varying illumination and irreversible processing such as clipping lie outside its guarantee, as discussed in Appendix~\ref{app:noninvertible}. Log-odds coordinates are likewise one of several valid charts for saturation and value.

\clearpage
\section*{LLM Usage Statement}
OpenAI ChatGPT and Codex assisted with mathematical and experimental discussion, implementation and debugging of research code, data-analysis and plotting scripts, literature search, and language revision throughout the paper. The authors take full responsibility for all claims, code, citations, and reported results in the submitted version.

{\small
\bibliographystyle{ieeenat_fullname}
\bibliography{references}
}
\clearpage
\onecolumn
\maketitlesupplementary
\appendix
\setlength{\parindent}{0pt}
\setlength{\parskip}{0.5\baselineskip plus 1pt minus 1pt}
\setlength{\abovedisplayskip}{8pt plus 2pt minus 2pt}
\setlength{\belowdisplayskip}{8pt plus 2pt minus 2pt}
\setlength{\abovedisplayshortskip}{4pt plus 1pt minus 1pt}
\setlength{\belowdisplayshortskip}{6pt plus 2pt minus 2pt}

\section{Action, Lift, and Linear Intertwiners}
\label{app:proofs}

In this section, we verify the group action and lift equivariance, and characterize the linear intertwiners used by the color stream.

\subsection{Group Action and Boundary Strata}

\begin{proof}[Group law for Eq.~\eqref{eq:action}]
For an interior value $t\in(0,1)$, we can write $\tau_a(t)=\sigma(\logit t+a)$. Applying two successive transformations therefore gives
\begin{equation}
    \tau_a(\tau_{a'}(t)) =\sigma(\logit t+a'+a) =\tau_{a+a'}(t).
\end{equation}
The same identity holds at $t=0$ and $t=1$, since both endpoints are fixed by every $\tau_a$. Moreover, $\tau_0$ is the identity and $\tau_{-a}$ is the inverse of $\tau_a$. Hue shifts form the circle group, whereas the saturation and value shifts act independently on their respective coordinates. The three actions therefore commute.

Each $\tau_a$ maps $(0,1)$ onto itself and fixes both endpoints. Thus, the action preserves the interior and endpoint strata, as well as every validity mask. Under the RGB-consistent convention, black pixels retain $s=0$, while hue remains ignored at achromatic pixels. These properties ensure that the action is well-defined on the stated quotient.
\end{proof}

\subsection{Lift Equivariance and Faithfulness}

We first verify that the lift is equivariant. For hue, equivariance follows directly from the angle-addition identity. For $t\in\{S,V\}$ and interior values, the scalar action gives
\begin{equation}
    \lambda\logit\tau_{a_t}(t) =\lambda\logit t+\lambda a_t.
\end{equation}
Because the validity mask is unchanged, the lifted pair transforms as

\[
    (u,m)\mapsto(u+\lambda a_t m,m).
\]

At the endpoints, both coordinates remain zero. The lift therefore satisfies Eq.~\eqref{eq:rho} throughout the domain.

We next verify the representation law. The matrices satisfy
\begin{equation}
    \rho_t(a_t)\rho_t(b_t) =\rho_t(a_t+b_t), \qquad \rho_H(\alpha)\rho_H(\beta) =\rho_H(\alpha+\beta).
\end{equation}
Their direct sum is faithful when $\lambda>0$, since the identity representation requires $\alpha=0$ in $\mathbb T$ and $a=b=0$ in $\mathbb R$.

\subsection{Within-Type Linear Intertwiners}

For hue, a real-linear map intertwines all rotations only if it intertwines the quarter-turn, which acts as multiplication by $\mathrm{i}$. This condition makes the map complex-linear, and every complex-linear map intertwines all rotations. In real and imaginary coordinates, its matrix is
\begin{equation}
    M_H =
    \begin{pmatrix}
        A & -B\\
        B & A
    \end{pmatrix}.
\end{equation}

For either S or V, write $\rho_c(a)=I_{2c}+\lambda aN_c$, where
\begin{equation}
    N_c =
    \begin{pmatrix}
        0 & I_c\\
        0 & 0
    \end{pmatrix}
\end{equation}
and $c$ is the number of feature copies. Since $\lambda>0$, the intertwining condition for all $a$ is equivalent to $MN_{c_{\rm in}}=N_{c_{\rm out}}M$. Comparing blocks sets the lower-left block to zero and equates the diagonal blocks, giving
\begin{equation}
    M =
    \begin{pmatrix}
        A & B\\
        0 & A
    \end{pmatrix},
\end{equation}
as in Eq.~\eqref{eq:intertwiner}.

We use these maps separately for H, S, and V and set all color-map biases to zero. The shear identity holds for arbitrary real feature pairs, including the learned homogeneous coordinates after the stem.

\section{Proof of Layerwise Equivariance}
\label{app:layerwise}

\begin{proof}[Proof of Proposition~\ref{thm:layerwise}]
We show by induction that $U_\ell(T_gx)=U_\ell(x)$ and
$Z_{\ell,t}(T_gx)=\rho_t(g)Z_{\ell,t}(x)$ for each color type
$t\in\{H,S,V\}$. Here $\rho_t(g)$ denotes the action of the corresponding
component of $g$, applied to every coordinate pair of type $t$ at every
spatial position or token.

\textbf{Initial features.}
Appendix~\ref{app:context} establishes $E(T_gx)=E(x)$ for UCR and Gauge,
so their context stems produce identical $U_0$. The color lift is
equivariant by Appendix~\ref{app:proofs}. Patch unfolding only rearranges
spatial entries, and the color stems use the within-type intertwiners in
Eqs.~\eqref{eq:intertwinerH} and~\eqref{eq:intertwiner}. These operations
preserve the action on the lifted pairs, giving the claim for $Z_{0,t}$.

\textbf{Context updates.}
If $U_\ell$ is invariant, both views supply identical inputs to the next
context block. Thus, position embeddings, normalization, channel mixing,
nonlinearities, and spatial operations in the context stream preserve
invariance. In CNN training, the context BatchNorm layers receive identical
batches under the paired comparison. Their batch statistics and, starting
from the same state, their running-statistic updates agree.

\textbf{Transformer color updates.}
Assume that $Z_{\ell,t}$ obeys the induction hypothesis. Since $U_{\ell+1}$
is invariant, Eqs.~\eqref{eq:contextqk}--\eqref{eq:attn} give the same
attention matrix $P_t$ and gates $\gamma_t$ for both views. The value
projection is an intertwiner, so for $V_t=L_t^{\rm val}(Z_{\ell,t})$ the
transformed values are $\rho_t(g)V_t$. With the same attention weights,
\begin{equation}
    \sum_j (P_t)_{ij}\rho_t(g)V_{t,j}
    =\rho_t(g)\sum_j (P_t)_{ij}V_{t,j}.
\end{equation}
The output projection is also an intertwiner. Each gate multiplies both
coordinates of its pair by the same invariant scalar and therefore
commutes with $\rho_t(g)$. Thus, the color increment in
Eq.~\eqref{eq:colorblock} obeys the same action as the residual input.

\textbf{CNN color updates.}
At each kernel offset in Eq.~\eqref{eq:colorconv}, $M_t(\delta)$
intertwines the input and output actions. Summing the transformed
contributions therefore preserves the output action. Zero padding
preserves it because $\rho_t(g)0=0$, and striding simply selects spatial
positions. In Eq.~\eqref{eq:cnnblock}, the two gates are invariant and
pair-shared, and the shortcut is either the identity or a type-preserving
downsampling map. Both branches consequently transform by the same
output action, including at stage transitions.

\textbf{Stochastic layers and output.}
DropPath is the identity in evaluation mode. During training, its
per-image scalar multiplier commutes with the color action. Coupling the
mask realizations across the two views preserves the comparison pathwise,
including any DropPath used in the context stream. Residual addition then
completes the induction for both backbones. The final Transformer
LayerNorm acts on $U$ alone, and spatial averaging commutes with the
color action because the same linear map acts at each position.
\end{proof}

The proposition covers the backbone through its pooled features. The
readout in Eq.~\eqref{eq:readout} applies coordinatewise tanh and an
unrestricted color projection to allow the class scores to depend on
absolute color. Within the backbone, color LayerNorm, componentwise GELU,
arbitrary affine maps, and independent gates on the two coordinates
generally fail to commute with the pair action.

\section{Context Encoders and Architectural Extensions}
\label{app:context}

\subsection{Centered S/V Logits}

For $t\in\{S,V\}$, let $I_t=\{i:0<x_{t,i}<1\}$ be the set of
interior pixels. The action preserves $I_t$ and both endpoint masks.
If $I_t$ is nonempty, adding a global logit shift $q_t$ yields
\begin{equation}
    \ell'_{t,i}=\ell_{t,i}+q_t \quad (i\in I_t),
    \qquad \mu'_t=\mu_t+q_t.
\end{equation}
The shift cancels in Eq.~\eqref{eq:center}. The centered entries are zero
at endpoints, and the entire centered field is zero when $I_t$ is empty.

Conversely, for two scalar fields with identical endpoint masks and
centered logits, their interior logits differ by the single constant
$\mu_t(y)-\mu_t(x)$. Thus $\tau_{\mu_t(y)-\mu_t(x)}$ maps the first
field to the second. When $I_t$ is empty, the endpoint masks already
determine the field. The masks and centered logits therefore identify
the S/V fields up to their respective global logit shifts.

On a fixed mask stratum with interior values in
$[\epsilon,1-\epsilon]$ for $0<\epsilon<1/2$, the derivative of the logit
is bounded by $1/[\epsilon(1-\epsilon)]$. The change in the masked mean
is bounded by the largest change in an interior logit. Subtracting the
mean therefore gives
\begin{equation}
    \bigl\|\widetilde\ell_t(x)-\widetilde\ell_t(y)\bigr\|_\infty
    \leq \frac{2}{\epsilon(1-\epsilon)}\|x_t-y_t\|_\infty .
\end{equation}

\subsection{UCR Invariance, Stability, and Orbit Separation}

\textbf{Invariance.}
Under a hue shift of $\alpha$, both $z_i$ and its pooled anchor $\zeta_k$
in Eq.~\eqref{eq:reference} acquire the common phase
$\chi=e^{2\pi\ii\alpha}$. The phase cancels in their product,
\begin{equation}
    r'_{ik}=(\chi z_i)\conj{\chi\zeta_k}
           =z_i\conj{\zeta_k}=r_{ik}.
\end{equation}
Combining this identity with the invariant masks and centered S/V logits
establishes $E_R(T_gx)=E_R(x)$.

\textbf{Forward stability.}
For hue fields $z,z'$ with $|z_i|,|z'_i|\leq 1$, write
$\delta_z=\|z-z'\|_\infty$. The nonnegative, normalized anchor weights
give $|\zeta_k|,|\zeta'_k|\leq1$ and
$|\zeta_k-\zeta'_k|\leq\delta_z$. Therefore,
\begin{equation}
    |z_i\conj{\zeta_k}-z'_i\conj{\zeta'_k}|
    \leq |z_i-z'_i|\,|\zeta_k|
        + |z'_i|\,|\zeta_k-\zeta'_k|
    \leq 2\delta_z .
\end{equation}
This is a bound in hue-phasor coordinates and also holds at zero anchors.

\textbf{Orbit separation.}
Suppose $E_R(x)=E_R(y)$ and $\zeta_k(x)\neq0$ for some $k$.
The common masks identify the same valid hue pixels. At such a pixel
$r_{ik}(x)\neq0$, so equality of the relations implies $\zeta_k(y)\neq0$.
For every valid pixel,
\begin{equation}
    z_i(y)=z_i(x)\frac{\conj{\zeta_k(x)}}{\conj{\zeta_k(y)}}.
\end{equation}
The ratio is a single unit phase because both valid phasors have unit
modulus. Hence one hue shift relates the hue fields, and the converse
for centered logits supplies one global shift for each of S and V.
The two images therefore belong to the same color orbit.

\textbf{Zero-anchor case.}
Orbit separation can fail when all anchors vanish. With one uniform
anchor over four valid pixels and identical S/V fields, the hue patterns
$(1,1,-1,-1)$ and $(1,-1,1,-1)$ both give zero relations. No common
phase maps the first pattern to the second. The absolute-color lift
remains defined in this case because it uses the pixel colors directly.

\subsection{Gauge and Periodic Controls}

\textbf{Gauge.}
Let $\bar z$ be the mean hue phasor. Gauge uses $\bar z/|\bar z|$
as its reference when $|\bar z|>10^{-4}$. Otherwise it uses the first
valid hue phasor in a fixed pixel order, or zero if none is valid.
The reference selection depends only on the invariant magnitude and
validity mask. Under a common hue phase, the selected reference acquires
that same phase, so multiplication by its complex conjugate gives an
invariant hue pair. The 13-channel encoder concatenates the seven scalar context channels,
the two canonical hue coordinates, and two masked sine/cosine pairs
of centered S/V logits at frequency $0.25$. The reference may
change discontinuously when the selection branch changes.

\textbf{Controls.}
The periodic \TypedModel{} represents H, S, and V by complex characters
and uses type-preserving complex maps, invariant Hermitian scores,
normalization compatible with the unitary action, and invariant gates.
Its S/V action is periodic. The context-only UCR and Gauge classifiers
and the finite-orbit HT-Transformer are additional controls. HT-CNN
acts on a covering space, while the log-odds shifts in
Eq.~\eqref{eq:action} act directly on HSV coordinates.

\subsection{CNN Implementation}
\label{app:cnnarchitecture}

\textbf{Typed convolution and residual update.}
For each type $t$, the color convolution is
\begin{equation}
    (\mathcal C_t Z_t)_i=\sum_\delta M_t(\delta)Z_{t,i+\delta},
    \label{eq:colorconv}
\end{equation}
where each $M_t(\delta)$ has the form in Eq.~\eqref{eq:intertwinerH}
for hue or Eq.~\eqref{eq:intertwiner} for S/V. Writing $\mathcal C_1$
and $\mathcal C_2$ for the two typed convolutions in a residual block,
the block applies
\begin{equation}
    Z'=\mathcal S Z+\mathrm{DropPath}
    \left\{\gamma^{(2)}\odot\mathcal C_2
    \bigl(\gamma^{(1)}\odot\mathcal C_1 Z\bigr)\right\}.
    \label{eq:cnnblock}
\end{equation}
The shortcut $\mathcal S$ is the identity at fixed resolution and
uses type-preserving downsampling at stride-two transitions.

\paragraph{Context backbone.}
The context stream uses the four stages of ResNet-18, with two
BasicBlocks per stage and RGB reference widths $(64,128,256,512)$.
All primary comparisons use a padded $3\times3$ stride-one stem
without initial pooling, matching the native HT-CEN setting. 

\paragraph{Color kernels and gates.}
For a $k\times k$ kernel, each type learns two arrays
$A_t,B_t\in\mathbb R^{c_{\rm out}\times c_{\rm in}\times k\times k}$.
The two arrays assemble the intertwiners at each offset, and the
three types are packed into a single convolution with three groups.
The color convolutions are bias-free, and the color stream uses no
BatchNorm or componentwise activation. The default settings are
$c=4$ and $\lambda=0.25$. At the output resolution of each block, a
$1\times1$ convolution on the updated context produces $6c$ logits
per position. A sigmoid maps them to the two gates
$\gamma^{(1)},\gamma^{(2)}$, each of shape $3\times c\times1$ so
each coordinate pair shares one scalar.

\textbf{Initialization and readout.}
We scale the initial weights of the second color convolution by $0.1$
and initialize the gate biases to zero. Global average pooling reduces
both streams before the color-sensitive or parameter-matched invariant
head. For a fixed context and fixed DropPath masks, the color updates
are linear in the color features. The late-fusion and stem-only controls
assess the contribution of repeating these spatial updates across blocks.

\section{Experiments}
In this section we include additional results for Section~\ref{sec:experiments}

\subsection{Qualitative Interpretation of EU}
\begin{figure*}[t]
\centering
\includegraphics[width=\textwidth]{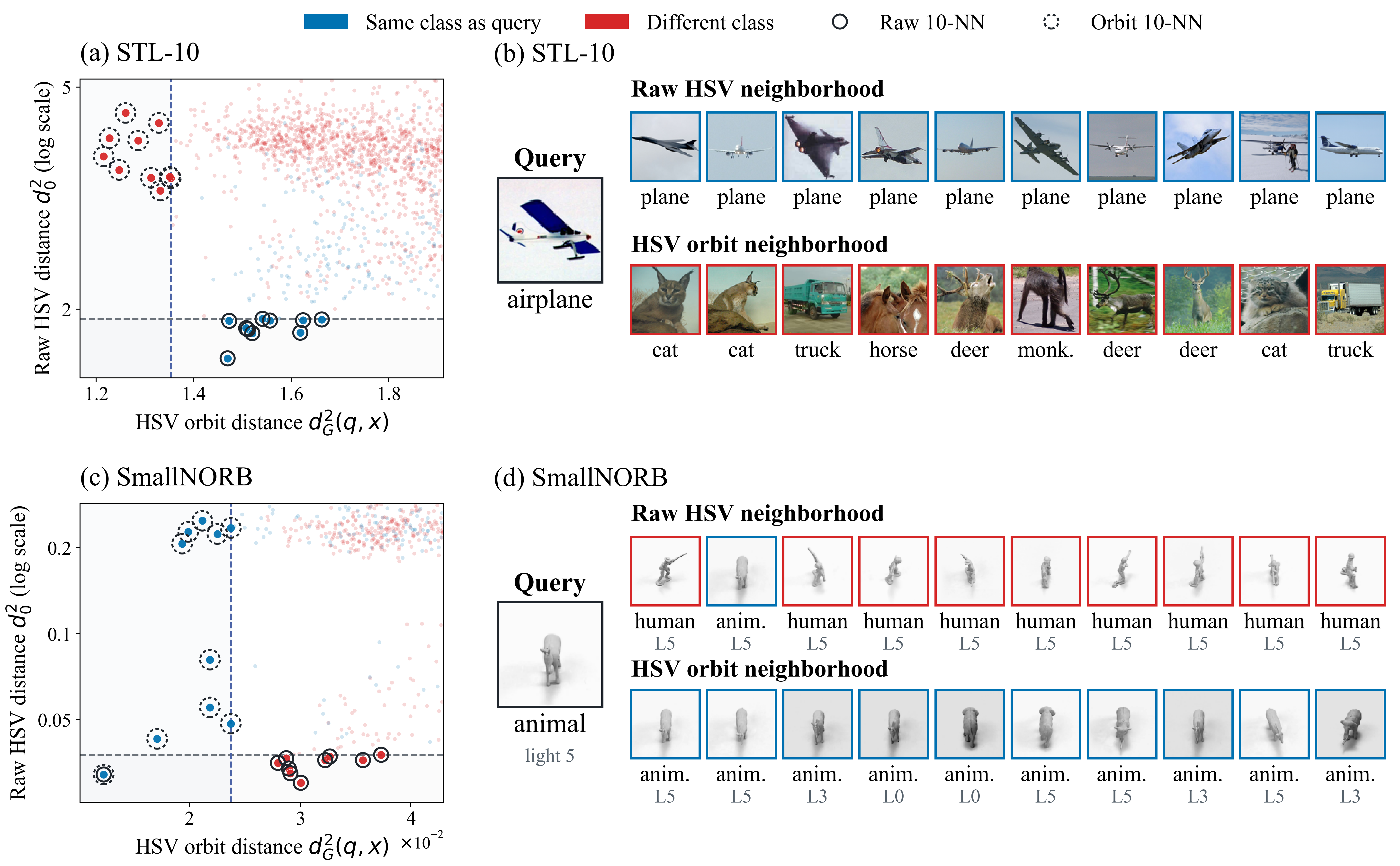}
\caption{\textbf{Neighborhood Distribution.}
Ten nearest neighbors under raw and orbit-aligned HSV
distances for representative STL-10 and SmallNORB queries.
Orbit alignment disrupts class-consistent neighborhoods
in STL-10 but reveals stronger class similarity in SmallNORB.}
\label{fig:Neighbourhood}
\end{figure*}

We provide an intuitive illustration of equivariance utility (EU) through nearest-neighbor analysis. As reported in Table~\ref{tab:ConCEN_EU}, STL-10 exhibits negative centered EU, whereas SmallNORB exhibits positive centered EU. For each dataset, we randomly select a query image and retrieve its 10 nearest neighbors in both raw HSV space and orbit-aligned HSV space. The results are visualized in Figure~\ref{fig:Neighbourhood}.

For STL-10, all 10 neighbors in raw HSV space belong to the query class, compared with none after orbit alignment, suggesting that absolute color provides discriminative information. In contrast, for SmallNORB, orbit alignment increases the number of same-class neighbors from one to 10, revealing semantic similarity obscured by color variations. These observations illustrate that color equivariance is beneficial when color variations act as nuisance factors, but may be detrimental when absolute color carries predictive information.

\subsection{Generalization to Photometric Transformation Equivariance}
\label{app:Photometric_Equi}
Following the discussion on photometric transformation equivariance in Section~\ref{sec:photo_equi}, we report generalization performance of photometric-equivariant variant of Con-CEN to the five photographic filters on CIFAR-10 in Table~\ref{tab:photo_equi}. Con-CEN variant consistently outperforms the baseline on all filters.

\begin{table*}[t]
    \centering\small
    \caption{\textbf{Extension to photometric equivariance.} Classification error of photometric-equivariant variant of Con-CEN and RGB-ViT on the CIFAR-10 dataset is reported. The models are trained and validated on the original CIFAR-10 and tested on the CIFAR-10 dataset with the 5 photographic filters.}
    \setlength{\tabcolsep}{4pt}
    \begin{tabular}{@{}lccccc@{}}
    \toprule
    & Exposure & Contrast & Gamma & White balance & Planckian gains\\
    \midrule
    Con-CEN
    &\textbf{10.06 (0.17)}&\textbf{8.92 (0.22)}&\textbf{9.31 (0.40)}&\textbf{11.15 (0.29)}&\textbf{9.57 (0.36)}\\
    RGB ViT&11.69 (0.28)&10.82 (0.35)&11.93 (0.32)&13.30 (0.29)&22.00 (0.32)\\
    \bottomrule
    \end{tabular}
    \label{tab:photo_equi}
\end{table*}

\section{Dataset and Implementation Details}
\label{app:records}
\label{apx:data_implement_detail}
In this section, we describe the datasets, data partitions, and implementation used in Section~\ref{sec:experiments}. We follow the controlled color and lighting splits of $\mathbb{T}^{3}$-CEN~\cite{yang2026hypertoroidal}, with training procedures adapted to our Transformer and CNN comparisons. We report classification errors over three training seeds (1999--2001), except for Camelyon17, for which we use five seeds (1999--2003). We conduct the experiments on a cloud server equipped with four NVIDIA GeForce RTX 5090 GPUs, each with 32\,GB of memory. We report parameter counts, FLOPs, per-step training time, and peak GPU memory usage in Appendix~\ref{apx:training_expense}.

\subsection{Color Shifted 3D Shapes}
\label{app:dataset_3d_hue}

We evaluate the color-equivariance performance of Con-CEN using the protocol of $\mathbb{T}^{3}$-CEN~\cite{yang2026hypertoroidal}. We use the 3D Shapes dataset~\cite{burgess2018shapes}, which contains 480,000 rendered RGB images of size $64\times64$. The images cover all combinations of six factors: floor hue, wall hue, object hue, scale, shape, and orientation. Each hue has ten values, while scale, shape, and orientation have eight, four, and fifteen values, respectively. The prediction target is the four-way shape category.

\paragraph{Hue Shift 3D Shapes.}

We evaluate hue equivariance on the hue-shifted 3D Shapes dataset~\cite{burgess2018shapes}. The training set and the in-distribution test subset ($A$) contain images in which the floor, background, and object have warm hues (indices 0--4 in the original dataset). In the first out-of-distribution subset ($B$), all three components have cold hues (indices 5--9). The second out-of-distribution subset ($C$) uses a mixed setting: the floor and background retain warm hues, while the object has a cold hue. Example images are shown in Figure~\ref{fig:hue}.

\begin{figure}[t]
    \centering
    \includegraphics[width=\linewidth]{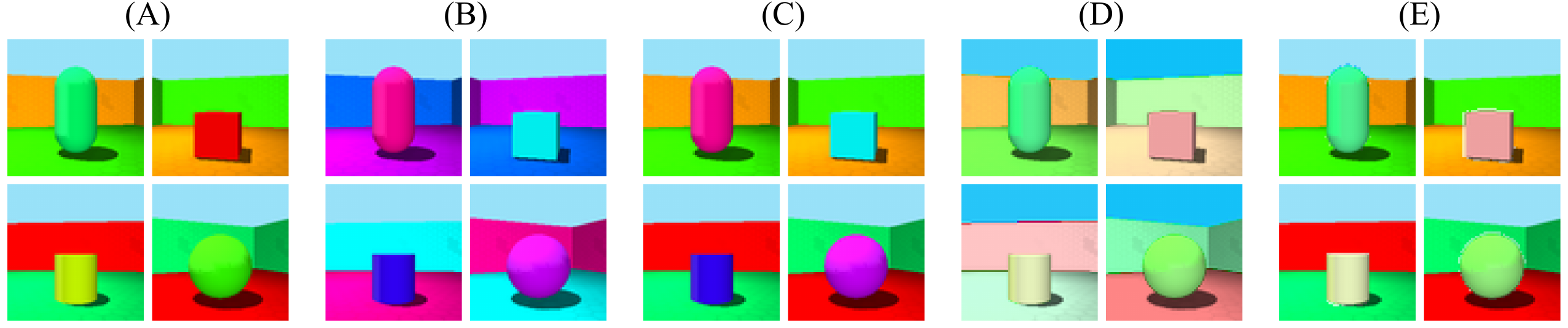}
    \caption{\textbf{Hue-shifted and saturation-shifted 3D Shapes dataset.} (A) Training set and in-distribution test set A, in which the floor, background, and object use warm hues (colors 0--4). (B) Out-of-distribution test set B, in which all three components use cool hues (colors 5--9). (C) Out-of-distribution test set C, in which the floor and background use warm hues and the object uses cool hues. (D) Out-of-distribution test set D, in which all three components use low saturations.(E) Out-of-distribution test set E, in which the floor and background use high saturations and the object uses low saturations.}
    \label{fig:hue}
\end{figure}

\paragraph{Saturation Shift 3D Shapes.}
We also evaluate the saturation-equivariance capability of Con-CEN on the saturation-shifted 3D Shapes dataset~\citep{burgess2018shapes}. The training set and in-distribution test subset ($A$) retain the original saturation levels. In the first out-of-distribution subset ($D$), all three components have low saturations. The second out-of-distribution subset ($E$) uses a mixed setting: the floor and background retain high saturations, while the object has a low saturation.

\subsection{Natural-Image Classification Datasets}
\label{app:naturaldata}

\paragraph{CIFAR-10 and CIFAR-100.}
We use CIFAR-10 and CIFAR-100~\cite{krizhevsky2009learning}, which each contain 60,000 color images of size $32\times32$. For both datasets, we use the official 50,000-image training set and 10,000-image test set. We reserve 5,000 training images for validation using a class-balanced split. The resulting training, validation, and test sets contain 45,000, 5,000, and 10,000 images, respectively.

\paragraph{STL-10.}
We use STL-10~\cite{coates2011analysis}, which contains 13,000 labeled color images of size $96\times96$ from 10 categories, including 5,000 training images and 8,000 test images. We divide the official training set into 4,500 training images and 500 validation images.

\paragraph{Caltech101.}
We use Caltech101~\cite{feifei2004caltech}, which contains 8,677 images from 101 object categories after excluding the background category. We first reserve 1,000 images for validation using a class-stratified split, and then assign 20\% of the remaining images to testing. This partition gives 6,142 training images, 1,000 validation images, and 1,535 test images.

\paragraph{Tiny ImageNet.}
We use Tiny ImageNet~\cite{le2015tiny}, which contains 100,000 color images of size $64\times64$ from 200 categories. We use 90,000 images from the official training set for training and reserve the remaining 10,000 images for testing. The released labeled validation set, which contains 10,000 images, is used for validation.

\subsection{SmallNORB}
\label{apx:dataset_norb}
We use SmallNORB~\cite{lecun2004learning}, which contains stereo observations of 50 physical objects from five categories. The images are acquired under six lighting conditions, nine elevations, and eighteen azimuths, and each official partition contains 24,300 stereo pairs. We read the original binary matrix files, retain the left-camera grayscale image at resolution $96\times96$, and replicate it across three channels. The training and test objects follow the official disjoint identity split.

We follow the lighting protocol of $\mathbb{T}^{3}$-CEN~\cite{yang2026hypertoroidal}. We split the 8,100 source observations with lighting IDs 2/3 into 6,100 training images and 2,000 validation images. On the official test objects, we evaluate lighting IDs 2/3 (A/A), 0/1 (A/B), and 4/5 (A/C), with 8,100 images in each pair. The terms medium, low, and high follow the reference protocol and refer to the corresponding acquisition settings.

\subsection{Camelyon17}
\label{apx:dataset_camelyon17}
We use Camelyon17-WILDS~\cite{koh2021wilds}, which contains histopathology image patches extracted from hematoxylin-and-eosin-stained lymph-node slides. We use the patch-classification task, in which each $96\times96$ patch is labeled according to whether its central $32\times32$ region contains tumor tissue. We retain the official WILDS partitions, including their slide and patient assignments.

We follow the hospital-based evaluation protocol of Camelyon17-WILDS. Under the zero-based hospital numbering used in our implementation, hospitals 0/3/4 are used for training, hospital 1 for out-of-distribution validation, and hospital 2 for testing. These partitions contain 302,436, 34,904, and 85,054 patches, respectively.

\subsection{Photographic Adjustments.} 

\label{app:dataset_photoadjust}
\begin{figure}[t]
    \centering
    \includegraphics[width=\linewidth]{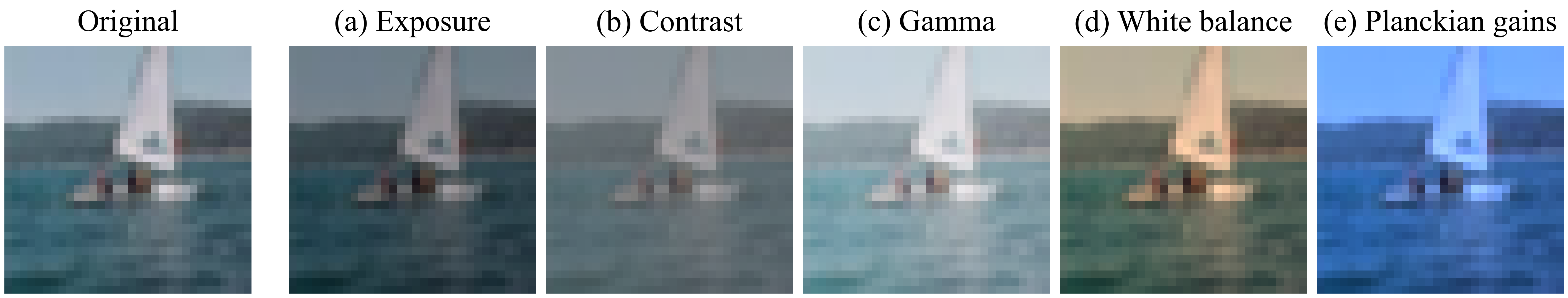}
    \caption{\textbf{Photographic adjustments.} A CIFAR-10 image under the 5 photographic adjustments. (a) Exposure (b) Contrast (c) Gamma (d) White Balance (e) Planckian Gains.}
    \label{fig:hue}
\end{figure}
We evaluate generalization to photographic adjustments using five transformations of the CIFAR-10 test images. Let $x(p)\in[0,1]^3$ denote the encoded RGB value at pixel $p$, and let $\Pi(z)=\min(1,\max(0,z))$ denote componentwise clipping. Each adjustment uses one set of parameters over the entire image. 

\paragraph{Exposure.}
We vary exposure by scaling linear-light RGB intensities. Let $\mathcal{D}$ be the componentwise sRGB decoding function,
\begin{equation}
\mathcal{D}(t)=
\begin{cases}
t/12.92, & t\leq 0.04045,\\
\bigl((t+0.055)/1.055\bigr)^{2.4}, & t>0.04045,
\end{cases}
\end{equation}
and let $\mathcal{S}=\mathcal{D}^{-1}$ be the corresponding encoding function. An exposure change of $e$ stops gives
\begin{equation}
\varphi_{\mathrm{exp}}(e,x)(p)
=\mathcal{S}\!\left(\Pi\!\left(2^e\mathcal{D}(x(p))\right)\right).
\end{equation}
Positive values increase exposure, while negative values reduce it. For Exposure-Shifted testing sets, we randomly select $e\in\{-2,-1,1,2\}$.

\paragraph{Contrast.}
We change contrast relative to the image's mean grayscale intensity,
\begin{equation}
\mu(x)=\frac{1}{HW}\sum_p
\bigl(0.299x_R(p)+0.587x_G(p)+0.114x_B(p)\bigr).
\end{equation}
Given a contrast factor $k>0$, the transformed image is
\begin{equation}
\varphi_{\mathrm{con}}(k,x)(p)
=\Pi\!\left(\mu(x)\mathbf{1}+k\bigl(x(p)-\mu(x)\mathbf{1}\bigr)\right).
\end{equation}
Factors below one move pixel values toward the shared grayscale mean; factors above one increase their separation from it. For Contrast-Shifted testing sets, we randomly select $k\in\{0.5,0.75,1.25,1.5\}$.

\paragraph{Gamma.}
We apply a power transformation independently to the three encoded RGB channels,
\begin{equation}
\varphi_{\mathrm{gam}}(\gamma,x)(p)=x(p)^\gamma.
\end{equation}
The exponent is shared across pixels and channels. Values below one brighten intermediate intensities, while values above one darken them. For Gamma-Shifted testing sets, we randomly select $\gamma\in\{0.5,0.75,1.5,2\}$.

\paragraph{White Balance.}
We change the relative strengths of the RGB channels using a positive diagonal gain,
\begin{equation}
\varphi_{\mathrm{wb}}(\mathbf{g},x)(p)
=\Pi\!\left(\operatorname{diag}(g_R,g_G,g_B)x(p)\right).
\end{equation}
We use gains $(1.2,1,0.8)$ which produces a warm shifts. 

\paragraph{Planckian Gains.}
We use the blackbody coefficient table of Planckian Jitter~\cite{zini2023planckian} to construct coupled RGB gains. For a coefficient triple $\mathbf{c}_j=(c_{R,j},c_{G,j},c_{B,j})$, we normalize by its green component and define
\begin{align}
\mathbf{q}_j&=\left(\frac{c_{R,j}}{c_{G,j}},1,\frac{c_{B,j}}{c_{G,j}}\right),\\
\varphi_{\mathrm{pl}}(j,x)(p)
&=\Pi\!\left(\operatorname{diag}(\mathbf{q}_j)x(p)\right).
\end{align}
This couples the red and blue gains through a common illuminant coefficient. For Planckian-Gains-Shifted testing sets, we randomly select indices $j\in\{0,6,12,18,24\}$ from the implementation's 25-entry table and apply the resulting gains directly to encoded RGB:
\begin{equation}
\begin{array}{c|ccc}
    \text{Index}&c_R&c_G&c_B\\\hline
    0&0.6743&0.4029&0.0013\\
    6&0.4979&0.4584&0.4468\\
    12&0.4223&0.4648&0.5844\\
    18&0.3787&0.4656&0.6532\\
    24&0.3503&0.4653&0.6933
\end{array}
\end{equation}
\paragraph{Photographic Equivariance.}
As discussed in Appendix~\ref{app:noninvertible}, photographic adjustments with active clipping are generally non-invertible and therefore do not define group actions on the observed image space. To examine the generality of our construction in Section~\ref{sec:photo_equi}, we use the corresponding adjustments without final clipping. Exact equivariance refers to the resulting feature transformations before the classification readout. The classification experiments instead retain clipping and evaluate generalization under the implemented photographic adjustments.

\subsection{Network Implementation and Optimization}
\label{app:cnnprotocol}

\paragraph{Transformer.}
We use an RGB ViT with seven Transformer blocks, 12 attention heads, an embedding width of 384, and an MLP hidden width of 384 as the reference baseline. The finite-group $\mathbb{T}^{3}$-ViT uses shared patch embeddings, spatial and group attention, and spatial and group averaging. In the H4, S4, and V4 variants, we set the cardinality of only the corresponding group to four and leave the other two cardinalities at one.

For Con-CEN, we use the same context-backbone depth and number of attention heads, with color multiplicity $c=4$ and scalar logit scale $1/4$. The UCR variant uses four unnormalized anchors, while Gauge uses the reference-frame encoding described in the method section. In all experiments, we maintain a fixed number of network parameters for fair comparison. We select the embedding and MLP widths to match the RGB reference within a 1\% parameter-count tolerance. We compare Con-CEN with RGB ViT and the ViT variant of $\mathbb{T}^{3}$-CEN in classification accuracy. For the five datasets, Con-CEN is trained for 400 epochs with a global batch size of 128 using AdamW and cross-entropy loss. The initial learning rate is $5\times10^{-4}$, with 10 warm-up epochs followed by cosine decay to 0.01 of its initial value. We use a weight decay of 0.05, label smoothing of 0.1, and gradient-norm clipping at 1.0.

\paragraph{CNN.}
We compare the classification accuracy of the CNN variant of Con-CEN with ResNet-18 and $\mathbb{T}^{3}$-CEN. The CNN variant of Con-CEN and  $\mathbb{T}^{3}$-CEN has the same architectural backbone as ResNet-18. In all experiments, we maintain a fixed number of network parameters for fair comparison. We select the embedding and MLP widths to match the RGB reference within a 1\% parameter-count tolerance. For the five datasets, Con-CEN is trained for 200 epochs with a global batch size of 128 using SGD with momentum 0.9 and cross-entropy loss. The initial learning rate is 0.025, with 10 warm-up epochs followed by cosine decay to 0.01 of its initial value. We use a weight decay of $5\times10^{-4}$, label smoothing of 0.1, and gradient-norm clipping at 1.0.

\subsection{Computational Expense}
\label{apx:training_expense}
We report the computational requirements of the CIFAR-10 models in Table~\ref{tab:cifar10_resources}. For all metrics, we discard the first 100 iterations for warm-up and average the subsequent 100 iterations. We conduct all timing experiments on the same RTX 5090 GPU with a batch size of 128.

We count one multiply--accumulate (MAC) as two FLOPs. The operation counts cover registered convolution, matrix multiplication, and attention operations, including structural zeros in dense kernels. We measure FLOPs at batch size one, with backward propagation enabled in training mode. The reported timings cover the complete training step, including input encoding, loss computation, backward propagation, gradient clipping, and optimizer updates. We report model-step timings with resident inputs separately from pipeline-step timings, which additionally include data loading, device transfer, and training-time augmentation. For the native $\mathbb{T}^{3}$-CEN implementation, CPU/PIL lifting is included in both measurements.

\begin{table*}[t]
\centering\small
\caption{\textbf{Computational requirements on CIFAR-10.} We report the computational requirements of the evaluated networks. FLOPs are per-image registered matrix-operation counts; step times and peak pipeline memory are measured on one RTX 5090 with batch size 128. OOM indicates that the batch-128 timing run exhausted GPU memory. We discard the first 100 iterations for warm-up and average the subsequent 100 iterations.}
\label{tab:cifar10_resources}
\setlength{\tabcolsep}{7pt}
\begin{tabular}{@{}lrrrrrr@{}}
\toprule
Model & Parameters & Forward & Forward+backward & Model step & Pipeline step & Peak memory\\
 & (M) & (GFLOPs) & (GFLOPs) & (ms) & (ms) & (GiB)\\
\midrule
\multicolumn{7}{l}{\textit{Transformer}}\\
RGB ViT & 6.268 & 0.839 & 2.537 & 17.14 & 23.18 & 1.019\\
Con-CEN-Gauge & 6.267 & 0.841 & 2.537 & 36.84 & 42.34 & 1.110\\
Con-CEN-UCR & 6.269 & 0.841 & 2.536 & 36.57 & 41.80 & 1.110\\
$\mathbb{T}^{3}$-ViT-H4 & 6.266 & 3.320 & 10.024 & 141.02 & 143.77 & 5.882\\
$\mathbb{T}^{3}$-ViT-H4S4 & 6.267 & 13.381 & 40.444 & 383.40 & 386.90 & 18.362\\
$\mathbb{T}^{3}$-ViT-H4S4V4 & 6.267 & 55.075 & 167.227 & \textsc{oom} & \textsc{oom} & \textsc{oom}\\
\midrule
\multicolumn{7}{l}{\textit{CNN}}\\
RGB ResNet-18 & 11.174 & 1.111 & 3.329 & 16.64 & 19.74 & 0.969\\
Con-CEN-Gauge & 11.180 & 1.152 & 3.480 & 27.50 & 36.29 & 1.112\\
Con-CEN-UCR & 11.181 & 1.155 & 3.485 & 27.43 & 32.81 & 1.114\\
$\mathbb{T}^{3}$-CEN-H4 & 11.168 & 4.458 & 13.344 & 125.61 & 127.94 & 1.658\\
$\mathbb{T}^{3}$-CEN-H4S4 & 11.168 & 17.943 & 53.603 & 446.71 & 453.77 & 3.862\\
$\mathbb{T}^{3}$-CEN-H4S4V4 & 11.173 & 72.679 & 216.225 & 2172.94 & 2175.88 & 10.359\\
\bottomrule
\end{tabular}
\end{table*}

\section{Noninvertible Image Processing}
\label{app:noninvertible}
In this subsection, we explain why irreversible image processing cannot be represented by a group action on the observed image space. Let $X$ denote the image space, and suppose that $\mathcal A=T_g$ is induced by a group action on $X$. Then

\[
    T_{g^{-1}}\circ\mathcal A=\mathcal A\circ T_{g^{-1}}=\mathrm{id}_X
\]
so $\mathcal A$ must be bijective. However, for $k>1$, the clipping map $t\mapsto\min(kt,1)$ sends every $t\in[1/k,1]$ to $1$ and is therefore non-injective. Quantization on a continuous intensity domain has the same property. These operations cannot be group elements on the observed image space. A model that retains latent radiance or discarded information would instead act on a different space.

A group action on observed images must therefore exclude irreversible processing. Invertible adjustments can be included in a larger group, whereas non-invertible operations may be described by semigroup actions.

\section{Alternative Actions}
\label{app:alternative}

We here consider alternative coordinate systems for the interval action. Let $\phi:(0,1)\to\mathbb R$ be an increasing homeomorphism, and define
\begin{equation}
    \tau_a^\phi(t) = \phi^{-1}(\phi(t)+a), \qquad 0<t<1,
    \label{eq:chartaction}
\end{equation}
and fix the endpoints. Translation in the $\phi$-coordinate gives $\tau_a^\phi\circ\tau_b^\phi =\tau_{a+b}^\phi$, with inverse $\tau_{-a}^\phi$. Each map extends to an increasing homeomorphism of $[0,1]$.

For interior scalar values, replacing log-odds coordinates by $\phi(t)$ in the lift and context gives $(\lambda m\phi(t),m)$. This lift transforms according to the same shear representation. Endpoint entries retain the masked convention and are not evaluated through $\phi$. Masked centering removes the additive shift, so the layerwise equivariance proof remains unchanged. However, the choice of $\phi$ can affect numerical conditioning and the induced image orbits.

We use log-odds as the default chart. One alternative increasing coordinate is
\begin{equation}
    \phi_\gamma(t)=-\log(-\log t), \qquad \tau_a^{\phi_\gamma}(t)=t^{e^{-a}}.
\end{equation}
This choice gives a positive-exponent power-law family that also fixes both endpoints.

%
\section{Finite-Sample Utility of Color Invariance}
\label{app:fsu-proofs}
%
%
We investigate when exploiting color symmetry is expected to improve prediction with finite training data.
The central trade-off is that suppressing color-dependent variations can reduce estimation error, but may also remove information useful for classification.
We first characterize this trade-off through an idealized orbit projection under squared risk, and then relate the result to the training-free Equivariance Utility (EU) diagnostic used in our experiments.
%
%
\subsection{Orbit Projection and Squared Risk}
\textbf{Color orbits and invariant predictors.}
Recall that our HSV group $G=\mathbb T\times\mathbb R^2$ acts on an image through global hue shifts and invertible saturation and value transformations.
For an image $x$, its color orbit is the set
\begin{equation}
    \mathcal O_G(x)=\{T_gx:g\in G\},
\end{equation}
containing all images obtained by applying these transformations.
An orbit-invariant predictor assigns the same output to every image in a given orbit.
Such invariance is useful when global color variations do not affect the label, but can be harmful when absolute color distinguishes different classes.

We formalize this trade-off using projection onto orbit-invariant functions.
Let $(X,Y)$ follow the evaluation distribution, where $X$ has marginal distribution $P_X$, $Y\in\{1,\ldots,J\}$ is the class label, and $e_Y$ is its one-hot representation.
Assume a measurable orbit descriptor $Q_G$ satisfying
\begin{equation}
    Q_G(x)=Q_G(x')
    \iff x'\in\mathcal O_G(x).
\end{equation}
Thus, $Q_G$ identifies the orbit of an image while discarding its absolute position along that orbit.

For a predictor $f\in L^2(P_X;\mathbb R^J)$, define
\begin{equation}
    P_Gf=\mathbb E[f(X)\mid Q_G(X)],
    \qquad A_G=I-P_G.
    \label{eq:orbit-projection}
\end{equation}
Here $P_G$ is the orthogonal projection onto functions that depend only on the orbit, whereas $A_G$ extracts the complementary orbit-dependent component.
In particular, $P_Gf$ retains the information common to images in an orbit, while $A_Gf$ represents how the prediction varies within that orbit.
This projection is defined under the evaluation distribution $P_X$ and does not require uniform averaging over group elements.
It therefore applies to the noncompact HSV group.

\textbf{Predictive signal and estimation error.}
Let $\widehat f_n$ be a predictor learned from $n$ training samples.
We denote the Bayes predictor and its estimation error by
\begin{equation}
    \eta(X)=\mathbb E[e_Y\mid X],
    \qquad
    \varepsilon=\widehat f_n-\eta.
\end{equation}
Under squared risk,
\begin{equation}
    \mathcal R_2(f)
    =\mathbb E_{X,Y}\|e_Y-f(X)\|_2^2,
\end{equation}
the Bayes identity gives
\begin{equation}
    \mathcal R_2(f)
    =\mathcal R_2(\eta)+\|f-\eta\|^2.
\end{equation}
Since $P_G$ is an orthogonal projection, restricting the Bayes predictor to orbit-invariant functions incurs excess risk
\begin{equation}
    \mathcal R_2(P_G\eta)-\mathcal R_2(\eta)
    =\|A_G\eta\|^2.
\end{equation}

Following the projection perspective of~\citet{elesedy2021benefit}, we define two quantities:
\begin{align}
    L_G &= \|A_G\eta\|^2,
        \label{eq:fsu-signal}\\
    V_G(n) &= \mathbb E_{\mathcal D}
        \|A_G\varepsilon\|^2,
        \label{eq:fsu-variance}
\end{align}
where $\mathbb E_{\mathcal D}$ denotes expectation over training samples and optimization randomness, independently of evaluation examples.

The first term, $L_G$, measures the predictive signal lost when enforcing full color invariance.
If the Bayes predictor is already orbit-invariant, then $L_G=0$ and no Bayes-optimal information is removed.
Conversely, if class probabilities vary within a color orbit, then $L_G>0$ and enforcing invariance introduces an irreducible approximation error.

The second term, $V_G(n)$, measures the estimation error in the orbit-dependent component of the learned predictor, including squared bias.
This component may contain spurious dependencies on color that arise from limited training data.
Removing it can therefore improve generalization, even when some genuine orbit-dependent information is lost.

These two terms describe competing effects: $L_G$ penalizes invariance, whereas $V_G(n)$ represents the estimation error that invariance can remove.
We summarize their relative magnitude by defining the finite-sample utility
\begin{equation}
    \FSU_G(n)
    =\frac{V_G(n)}{V_G(n)+L_G},
    \label{eq:fsu-definition}
\end{equation}
for $V_G(n)+L_G>0$.
A high FSU indicates that orbit-dependent estimation error dominates the predictive information that would be discarded.
The following analysis establishes when this trade-off leads to a reduction in prediction risk.
%
%
\subsection{Risk Reduction Under Orbit Projection}
We consider a continuous interpolation between the original predictor and its orbit-invariant projection.
For a shrinkage strength $\beta\in[0,1]$, define
\begin{equation}
    \widehat f_{n,\beta}
    =(I-\beta A_G)\widehat f_n
    =(1-\beta)\widehat f_n+\beta P_G\widehat f_n.
    \label{eq:fsu-shrinkage}
\end{equation}
When $\beta=0$, the original predictor is unchanged.
When $\beta=1$, its orbit-dependent component is completely removed.
Intermediate values of $\beta$ partially suppress this component while retaining some color-dependent information.

We evaluate the expected reduction in squared risk,
\begin{equation}
    \Delta_\beta
    =\mathbb E_{\mathcal D}
    \left[
    \mathcal R_2(\widehat f_n)
    -\mathcal R_2(\widehat f_{n,\beta})
    \right].
\end{equation}
A positive $\Delta_\beta$ indicates that projection shrinkage improves prediction.
The following theorem relates this improvement to the two components defined above.

\begin{fsutheorem}[Finite-sample projection utility]
\label{thm:fsu-main}
Let
\begin{equation}
    B_G(n)=\mathbb E_{\mathcal D}
    \langle A_G\varepsilon,A_G\eta\rangle.
\end{equation}
For any $\beta\in[0,1]$, the expected risk reduction satisfies
\begin{equation}
    \Delta_\beta
    =(2\beta-\beta^2)V_G(n)
    -\beta^2L_G
    +2\beta(1-\beta)B_G(n).
    \label{eq:fsu-biased-gain}
\end{equation}
In particular, full projection improves squared risk if and only if
\begin{equation}
    V_G(n)>L_G,
\end{equation}
or equivalently $\FSU_G(n)>1/2$ when the ratio is defined.
If $B_G(n)=0$ and $V_G(n)+L_G>0$, then for any $\beta>0$,
\begin{equation}
    \Delta_\beta>0
    \iff
    \FSU_G(n)>\frac{\beta}{2},
    \label{eq:fsu-threshold}
\end{equation}
and the optimal shrinkage strength is
\begin{equation}
    \operatorname*{arg\,max}_{\beta\in[0,1]}
    \Delta_\beta=\FSU_G(n).
\end{equation}
\end{fsutheorem}

\begin{proof}
We first decompose the prediction error into orbit-invariant and orbit-dependent components.
Using $I=P_G+A_G$, together with Eq.~\eqref{eq:fsu-shrinkage}, gives
\begin{equation}
    \widehat f_{n,\beta}-\eta
    =P_G\varepsilon
    +(1-\beta)A_G\varepsilon
    -\beta A_G\eta.
    \label{eq:fsu-error-decomposition}
\end{equation}
Because $P_G$ and $A_G$ project onto orthogonal subspaces, the squared error becomes
\begin{equation}
    \begin{aligned}
    \|\widehat f_{n,\beta}-\eta\|^2
    ={}&\|P_G\varepsilon\|^2+\|(1-\beta)A_G\varepsilon-\beta A_G\eta\|^2.
    \end{aligned}
\end{equation}
The first term also appears in the error of the original predictor and cancels when computing the risk reduction.
Applying the Bayes identity therefore yields
\begin{equation}
    \begin{aligned}
    \Delta_\beta
    ={}&V_G(n)-\mathbb E_{\mathcal D}
    \|(1-\beta)A_G\varepsilon-\beta A_G\eta\|^2.
    \end{aligned}
\end{equation}
Expanding the squared norm gives
\begin{equation}
    \begin{aligned}
    \Delta_\beta
    ={}&V_G(n)-(1-\beta)^2V_G(n)-\beta^2L_G
    +2\beta(1-\beta)B_G(n)\\
    ={}&(2\beta-\beta^2)V_G(n)-\beta^2L_G+2\beta(1-\beta)B_G(n),
    \end{aligned}
\end{equation}
which proves Eq.~\eqref{eq:fsu-biased-gain}.

\textbf{Full projection.}
Setting $\beta=1$ eliminates the cross term and gives
\begin{equation}
    \Delta_1=V_G(n)-L_G.
\end{equation}
Thus, full projection improves squared risk exactly when the removed orbit-dependent estimation error exceeds the lost predictive signal.
By Eq.~\eqref{eq:fsu-definition}, this is equivalent to $\FSU_G(n)>1/2$.

\textbf{Partial projection.}
When $B_G(n)=0$, the risk reduction simplifies to
\begin{equation}
    \begin{aligned}
    \Delta_\beta
    &=2\beta V_G(n)
    -\beta^2[V_G(n)+L_G]\\
    &=\beta[V_G(n)+L_G]
    [2\FSU_G(n)-\beta].
    \end{aligned}
\end{equation}
For $\beta>0$, this expression is positive if and only if $\FSU_G(n)>\beta/2$.
It is also a concave quadratic in $\beta$, whose maximum occurs at
\begin{equation}
    \beta^*
    =\frac{V_G(n)}{V_G(n)+L_G}
    =\FSU_G(n).
\end{equation}
Since $\FSU_G(n)\in[0,1]$, the optimum lies within the admissible interval.
\end{proof}

The cross term $B_G(n)$ captures the alignment between the orbit-dependent estimation error and the orbit-dependent Bayes signal.
It vanishes, for example, when the orbit-dependent estimation error has zero mean over training randomness.
A nonzero cross term can change the benefit and optimal strength of partial projection, but does not affect the full-projection threshold.
If $V_G(n)+L_G=0$, all shrinkage strengths have identical squared risk.

The theorem formalizes the finite-sample trade-off.
When color-dependent estimation error is large relative to the corresponding predictive signal, enforcing invariance can improve risk.
When genuine color-dependent information dominates, full invariance can instead be detrimental.
Importantly, this result concerns an ideal projection of a learned predictor, rather than the training dynamics of a particular equivariant architecture.
%
%
\subsection{Connection to Equivariance Utility}
The preceding theorem characterizes the benefit of orbit projection, but directly evaluating $\FSU_G(n)$ requires knowledge of the Bayes predictor and the learned estimator's error.
These quantities are generally unavailable before training.
To obtain a practical diagnostic, we instead compare predictions constructed from raw and orbit-aligned image distances.
We first explain the connection through a normalized risk comparison.

For any two nonnegative risks $r_0$ and $r_1$ with $r_0+r_1>0$,
\begin{equation}
    \frac{r_0}{r_0+r_1}-\frac12
    =\frac{r_0-r_1}{2(r_0+r_1)}.
    \label{eq:fsu-normalized-sign}
\end{equation}
Thus, the normalized score exceeds $1/2$ precisely when the second predictor has lower risk than the first.

Consider the expected squared risks of $\widehat f_n$ and its full projection $P_G\widehat f_n$.
Theorem~\ref{thm:fsu-main} establishes that their difference is
\begin{equation}
    r_0-r_1=V_G(n)-L_G.
\end{equation}
Consequently, their normalized risk comparison and $\FSU_G(n)$ lie on the same side of $1/2$, whenever both are defined.
This suggests comparing predictions that retain absolute color information with predictions that exploit color-orbit information.

We implement this idea without training a neural network.
Let $p_{\rm raw}$ denote the class probabilities estimated using raw HSV distances, and let $p_{\rm orb}$ denote those obtained using orbit-aligned distances.
We combine them through
\begin{equation}
    p_\omega
    =(1-\omega)p_{\rm raw}+\omega p_{\rm orb},
\end{equation}
where $\omega\in[0,1]$ controls the contribution of orbit alignment.
The two prediction rules are evaluated using zero--one risk,
\begin{equation}
    r_0=R_{01}(p_{\rm raw}),
    \qquad
    r_1=R_{01}(p_\omega).
\end{equation}
The EU score in Eq.~\eqref{eq:proxy} is their normalized comparison,
\begin{equation}
    \mathrm{EU}=J_{01}(\omega)
    =\frac{r_0}{r_0+r_1},
\end{equation}
when $r_0+r_1>0$.
By Eq.~\eqref{eq:fsu-normalized-sign}, EU exceeds $1/2$ exactly when the mixture achieves lower zero--one risk than the raw predictor.

We evaluate the relationship between EU and trained-network classification errors empirically in Table~\ref{tab:ConCEN_EU}.

%
%
\section{Computing Equivariance Utility}
\label{app:proxy}
\label{app:EUimp}
%
%
The EU diagnostic compares how well labeled images can be classified using raw color information and information preserved under global HSV transformations.
We construct two distances, use them to obtain nearest-neighbor class probabilities, and evaluate the resulting predictions on held-out queries.
This procedure requires no neural-network training.
%
%
\subsection{Raw and Orbit-Aligned Distances}
\textbf{HSV descriptors.}
We point-sample each image onto a fixed $32\times32$ spatial grid and convert it to HSV.
Our descriptors represent hue using a circular coordinate and saturation and value using scaled logit coordinates.

For pixel $i$, we define the hue feature
\begin{equation}
    z_i=
    \begin{cases}
    \exp(2\pi\mathrm{i}h_i),
        & s_i,v_i>0,\\
    0, & \text{otherwise}.
    \end{cases}
\end{equation}
The zero value excludes pixels for which hue is undefined or not meaningful.

For each scalar channel $u\in\{s,v\}$, we define
\begin{equation}
    b_{u,i}=
    \begin{cases}
    \dfrac14\log\dfrac{u_i}{1-u_i},
        & 0<u_i<1,\\
    0, & u_i\in\{0,1\}.
    \end{cases}
\end{equation}
The factor $1/4$ controls the relative scale of the scalar-channel features.
Since the logit is undefined at the endpoints, we additionally construct a mask vector $m$ containing the zero- and one-endpoint indicators for both scalar channels.
These masks retain the boundary information omitted from the scalar logits.

\textbf{Raw distance.}
Given two images, we use primes to denote the features of the second image.
With $N=32^2$, their raw squared distance is
\begin{equation}
    \begin{aligned}
    Nd_{\rm raw}^2
    =\|z-z'\|_2^2+\sum_{u\in\{s,v\}}\|b_u-b'_u\|_2^2+\|m-m'\|_2^2.
    \end{aligned}
    \label{eq:eu-raw-distance}
\end{equation}
This distance compares images in their original HSV coordinates.
It therefore retains absolute color information, including global differences in hue, saturation, and value.

\textbf{Orbit-aligned distance.}
We next remove the changes induced by global HSV group transformations.
Recall that the scalar group action satisfies
\begin{equation}
    \tau_a(u)=\frac{e^au}{1-u+e^au},
    \qquad
    \logit(\tau_a(u))=\logit(u)+a
\end{equation}
for $0<u<1$.
Thus, a global saturation or value transformation adds the same constant to every interior-pixel logit.
We remove this translation by centering each scalar feature over its interior pixels.

Specifically, $\widetilde b_u$ is obtained by subtracting the mean of $b_u$ over the interior pixels of that image, while keeping endpoint entries at zero.
A channel with no interior pixels is assigned a zero centered vector.
For hue, we remove the common phase by aligning the two phasor fields.
The resulting orbit-aligned squared distance is
\begin{equation}
    \begin{aligned}
    Nd_{\rm orb}^2
    ={}&\min_{|\lambda|=1}\|z-\lambda z'\|_2^2+\sum_{u\in\{s,v\}}
    \|\widetilde b_u-\widetilde b'_u\|_2^2+\|m-m'\|_2^2.
    \end{aligned}
    \label{eq:eu-orbit-distance}
\end{equation}

The hue alignment has a closed-form solution:
\begin{equation}
    \min_{|\lambda|=1}\|z-\lambda z'\|_2^2
    =\|z\|_2^2+\|z'\|_2^2-2|z^*z'|,
\end{equation}
where $z^*$ denotes the conjugate transpose.
A global hue shift multiplies the valid hue phasors by a common phase, which is removed by this minimization.
Similarly, centering the scalar logits removes global saturation and value shifts.
Because the scalar group action fixes $0$ and $1$, the endpoint masks remain unchanged.

Consequently, $d_{\rm orb}$ is invariant to global HSV transformations applied to either image, while retaining spatial color variation and endpoint patterns.
Unlike $d_{\rm raw}$, it does not penalize differences that can be explained solely by such transformations.
%
%
%
\subsection{Nearest-Neighbor Class Probabilities}
We use the two distances to construct training-free classifiers.
For each query image, we retrieve $k=10$ nearest neighbors under each distance from the same labeled reference pool.
Reference images with native-pixel values exactly matching the query are excluded.

Let $\mathcal N_a(x)$ denote the neighbors of query image $x$ under distance $a\in\{\mathrm{raw},\mathrm{orb}\}$.
Using a common class ordering, we estimate the probability of class $j$ by normalized neighbor votes:
\begin{equation}
    p_{a,j}(x)
    =\frac1k
    \sum_{i\in\mathcal N_a(x)}
    \mathbf 1\{Y_i=j\}.
    \label{eq:eu-class-votes}
\end{equation}
The resulting predictors differ only in their distance metric and hence in the selected neighbors.
The raw predictor uses absolute HSV information, whereas the orbit-aligned predictor uses features invariant to global HSV transformations.

We combine their probability vectors through
\begin{equation}
    p_\omega(x)
    =(1-\omega)p_{\rm raw}(x)
    +\omega p_{\rm orb}(x).
\end{equation}
This interpolation allows orbit-aligned information to contribute without completely discarding absolute color.
Since both predictors share the same class ordering, their convex combination remains a valid probability vector.
%
%
\subsection{Sampling and Risk Estimation}
We evaluate the two prediction rules using disjoint reference and query sets.
For each sampling seed, we draw class-balanced sets without replacement, with nominal budgets of 3,000 reference images and 1,500 query images.
The budgets are rounded down to whole images per class to preserve class balance.
For distribution-shift tasks, reference images come from the source condition and queries from the target condition.

We measure classification performance under zero--one loss.
Since nearest-neighbor voting can produce equal class probabilities, we resolve ties among maximally probable classes by uniform randomization in expectation.
Let
\begin{equation}
    M(p)=\arg\max_j p_j
\end{equation}
denote the set of classes attaining the maximum probability.
For a query with true label $y$, its expected zero--one loss is
\begin{equation}
    \ell_{01}(p,y)
    =1-\frac{\mathbf 1\{y\in M(p)\}}{|M(p)|}.
    \label{eq:eu-tie-loss}
\end{equation}
If the correct class is the unique maximizer, the loss is zero.
If it is absent from $M(p)$, the loss is one.
When several classes tie and the correct class is among them, the loss accounts for its probability of being selected.

For each prediction rule, we first average the query losses within a sampling seed.
We then average the resulting risks over five seeds, 1999--2003.
Writing these averaged risks as
\begin{equation}
    \overline R_{\rm raw}
    =R_{01}(p_{\rm raw}),
    \qquad
    \overline R_\omega
    =R_{01}(p_\omega),
\end{equation}
the reported EU is computed as
\begin{equation}
    \mathrm{EU}
    =\frac{\overline R_{\rm raw}}
    {\overline R_{\rm raw}+\overline R_\omega},
\end{equation}
when the denominator is positive, consistent with Eq.~\eqref{eq:proxy}.
If both mean risks are zero, we assign the neutral value $\mathrm{EU}=1/2$.

An EU above $1/2$ indicates that adding orbit-aligned information reduces the estimated classification error.
An EU below $1/2$ indicates that the mixture performs worse than the raw predictor under the same evaluation protocol.

\end{document}